\documentclass[10pt,letterpaper]{article}
\usepackage{arxiv}
\usepackage[T1]{fontenc}
\usepackage{times}
\usepackage{xspace}
\usepackage[dvipsnames]{xcolor}
\usepackage{graphicx}
\usepackage{amsmath}
\usepackage{amssymb}
\usepackage{booktabs}
\usepackage{tabularx}
\usepackage[numbers,sort&compress]{natbib}
\usepackage[hyphens]{url}
\usepackage[labelsep=period,font=small,skip=6pt]{caption}
\usepackage[shortlabels,inline]{enumitem}
\setlist[itemize]{noitemsep,leftmargin=*,topsep=0em}
\setlist[enumerate]{noitemsep,leftmargin=*,topsep=0em}
\usepackage{placeins}
\usepackage{authblk}

\makeatletter
\DeclareRobustCommand\onedot{\futurelet\@let@token\@onedot}
\def\@onedot{\ifx\@let@token.\else.\null\fi\xspace}
\makeatother

\def\etal{\emph{et al}\onedot}

\newsavebox{\fitbox}
\newcommand{\fitwidth}[1]{\sbox{\fitbox}{#1}\ifdim\wd\fitbox>\linewidth\resizebox{\linewidth}{!}{\usebox{\fitbox}}\else\usebox{\fitbox}\fi}

\graphicspath{{figures/}}
\definecolor{linkblue}{rgb}{0.21,0.49,0.74}
\usepackage[breaklinks,colorlinks,allcolors=linkblue]{hyperref}
\usepackage[capitalize]{cleveref}
\crefname{section}{Sec.}{Secs.}
\Crefname{section}{Section}{Sections}
\Crefname{table}{Table}{Tables}
\crefname{table}{Tab.}{Tabs.}

\newcommand{\thetitle}{Measured Once: How Far Do Visual-Token Reduction Speedups Travel Across Hardware?}
\title{\thetitle}
\renewcommand{\shorttitle}{Measured Once}
\date{}

\author[1]{Syed Ahad}
\author[1]{Safi Haider Rizvi}
\author[2]{Muhammad Rizwan Tahir}
\author[3]{Muhammad Mansoor Baig}
\affil[1]{Habib University}
\affil[2]{University of Management and Technology}
\affil[3]{Lahore University of Management Sciences}

\hypersetup{pdftitle={\thetitle},
  pdfauthor={Syed Ahad, Safi Haider Rizvi, Muhammad Rizwan Tahir, Muhammad Mansoor Baig}}

\begin{document}
\maketitle
\begin{abstract}
Visual-token reduction methods for vision-language models claim to prune or merge most image tokens without hurting
accuracy, promising substantial inference speedups. To test how well these claims hold up in practice, we
re-measured seven published methods from their official code releases on up to six hardware platforms, from a rented
datacenter A100 GPU to consumer desktop GPUs, an 8\,GB Jetson Orin Nano and a phone-class NPU, all within one
software environment and one benchmarking harness. We find that a published efficiency number is not an algorithmic
guarantee but a measurement of one implementation, on one machine, at one moment: the same unpruned model measured
in different containers on a rented A100 varied 2.7$\times$ in end-to-end latency, largely in host-bound decoding.
Published numbers also leave out three properties that deployment needs, and each can fail on its own. First,
reproducibility depends on the code interface: published accuracy drops reproduce within 2.0 F1 points in 14 of 15
cases where the released code accepts a token budget, but in 0 of 6 cases where citing papers had to adapt a method
without one; those published drops are 12 to 32 points larger than ours and are copied unchanged from paper to
paper. Second, whether a method fits is decided by its implementation rather than its mathematics: one method's
selection step needs 9.0\,GiB of temporary memory where a reordering of the same arithmetic needs 1.3\,GiB, and on
the 8\,GB Orin Nano the unpruned 4-bit model has no clean run. Speedups also depend on answer length: on desktop
GPUs, pruning 576 to 64 tokens saves only 7--27\% of the time for 32-token answers, where decoding dominates,
and, recomputed from the same stage timings for one-word answers, 43--57\%. Third, determinism: discrete token selection over near-identical scores diverges
between runs on one GPU and across GPUs, while aggregate accuracy holds. Finally, a device-conditioned cost model's
rankings transfer across precisions and methods but not across model implementations, and its failures exposed a
library-level kernel fallback; on a rented A100 its time estimate held only in the container it was tested in, and its ranking of methods did not hold. We
therefore recommend measure-then-select: quick, stage-by-stage measurements on the target hardware instead of
relying on published numbers.
\end{abstract}

\begin{figure*}[t]
\centering
\includegraphics[width=0.92\textwidth]{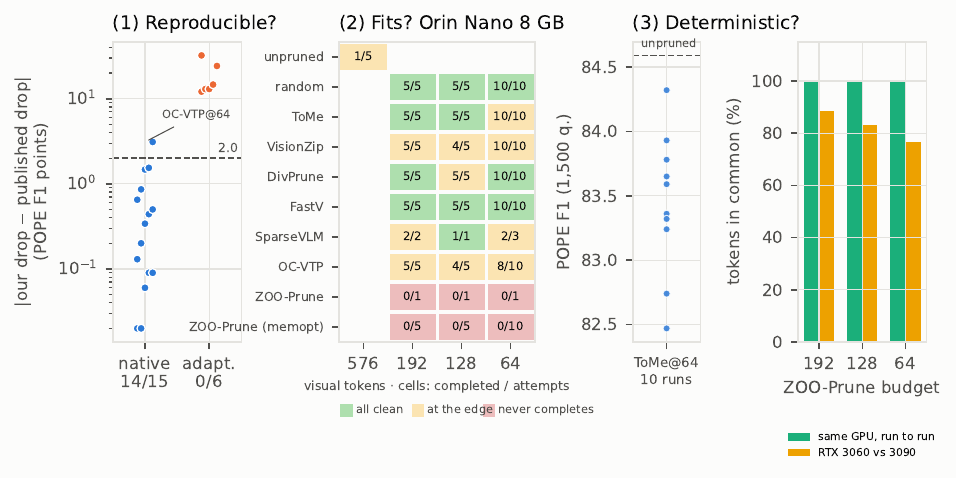}
\caption{Three properties a published efficiency number does not carry. (1)~Reproducible? Our POPE drop against the
published one, per row: 14 of 15 rows whose code takes a token budget are within 2.0 F1 (the fifteenth depends on how
POPE is scored), 0 of 6 adapted rows are. (2)~Fits? Completed attempts on the Orin Nano 8\,GB (LLaVA-1.5-7B NF4):
unpruned never completes cleanly, ZOO-Prune never completes. (3)~Deterministic? ToMe@64's F1 over ten runs on one
RTX 3060 (NF4, 1,500 questions); seeded ZOO-Prune repeats its selections on one GPU, only partly across two of one architecture.}
\label{fig:teaser}
\end{figure*}
\section{Introduction}\label{sec:intro}

A vision-language model spends most of its prompt on the image: LLaVA-1.5~\cite{liu2023improvedbaselines} turns one
picture into 576 visual tokens. Visual-token reduction methods drop or merge most of them, and each paper reports
that the model keeps its accuracy while running faster. Those numbers travel: they are cited, reprinted in
later comparison tables, and used to choose a method for devices very different from the one they were measured on.

We re-measured seven such methods on up to six devices in four hardware classes: a
datacenter A100 rented in the cloud, three desktop GPUs (RTX 3090, RTX 4060 Ti, RTX 3060), an 8\,GB Jetson Orin Nano
whose GPU shares memory with its CPU, and the NPU of a Qualcomm QCS6490. Every method ran from its own released code (ToMe through our adapter),
in one software environment, on one checkpoint, timed the same way. What we found is that \emph{a published
efficiency number is a claim about one implementation, on one device, measured once}. To use a method on new hardware,
a practitioner needs three properties that the number does not carry, and each one can fail on its
own (\cref{fig:teaser}; \cref{tab:summary} puts the whole study at 64 tokens in one table).

\paragraph{Is it reproducible?} (\cref{sec:repro}) When a method's released code accepts a token count directly, the
published accuracy drop reproduces within 2 points in 14 of 15 rows. When a later paper had to decide for itself how
a token budget maps onto a method's own settings (ToMe and FastV), none of the 6 rows reproduces: the published drops
are 12 to 32 points larger than ours, and these rows are reprinted unchanged from paper to paper.

\paragraph{Does it fit?} (\cref{sec:fits}) Memory belongs to the implementation as much as to the method.
ZOO-Prune's released selection step needs 9,215\,MiB above its baseline; the same arithmetic, evaluated in a
different order, gives identical selections at 1,284\,MiB. On the Orin Nano, unpruned LLaVA-1.5-7B in 4-bit has no
clean run, and ZOO-Prune runs out of memory inside its own selection step in either order. Time depends on the use as well: with our
32-token answers, pruning 576 to 64 tokens saves 7--27\% end to end on the desktop GPUs, and for a one-word answer
the same stages give 43--57\%. On a rented A100, eight containers measured the same unpruned run between 736 and
1,972\,ms, and within one container the methods could not be told apart. For 32-token answers SparseVLM is
slower than not pruning on the RTX 3090 and in the A100 container that timed every method, and so is its authors' own code on the RTX 3090; on the RTX 3060
it is not.

\paragraph{Is it deterministic?} (\cref{sec:determinism}) Token selection is a discrete choice among nearly equal
scores. ToMe's released merge is nondeterministic on a single GPU: over ten runs its POPE F1 spans 1.85 points.
ZOO-Prune, once seeded, is deterministic on one GPU, yet across two GPUs of the same architecture it selects exactly
the same tokens on none of 1,500 questions (76--88\% of the tokens are shared). Aggregate accuracy agreed
across devices within the measured spread where we tested it; exact selections do not.

\paragraph{A corrective.} (\cref{sec:costmodel}) A cost model with roofline and host-dispatch terms, frozen before
testing, passes its rank tests across precision and on a method it never saw, but fails them on a new model implementation (6
of 7 Qwen2.5-VL~\cite{bai2025qwen25vl} cells) and on a rented A100; the Qwen misses exposed a library detail that
reorders the methods. We therefore
recommend measure-then-select: a short per-stage measurement on the target device, with the model as a screen.

\paragraph{Contributions.}
\begin{itemize}[leftmargin=*,itemsep=1pt,topsep=2pt]
\item A cross-device re-measurement of seven methods from their releases, by stage, with failed runs kept as results.
\item An audit of published rows under a rule fixed in advance, separating rows that reproduce from rows resting on
  an unstated adaptation.
\item Three failure modes, each traced to a mechanism in a release or in how it is cited.
\item A cost model tested on data it had not seen, and a measure-then-select procedure built on it.
\end{itemize}

\section{Related work}\label{sec:related}

\paragraph{Visual-token reduction.}
Methods differ in where they act. ToMe~\cite{bolya2022tome} merges similar tokens inside the vision transformer.
VisionZip~\cite{yang2024visionzip}, DivPrune~\cite{alvar2025divprune}, ZOO-Prune~\cite{kim2025zooprune} and
OC-VTP~\cite{li2025object} select tokens between the vision encoder and the language model, by class-token attention,
diversity, zeroth-order sensitivity, and a trained slot-attention module.
FastV~\cite{chen2024image} and SparseVLM~\cite{zhang2024sparsevlm} prune inside the language model, using its
attention weights; we measure SparseVLM's conference method, not the later SparseVLM+~\cite{zhang2026sparsevlmplus}
behind a switch in the same code. Accuracy is measured on POPE~\cite{li2023pope}, GQA~\cite{hudson2019gqa},
MMBench~\cite{liu2023mmbench}, MME~\cite{fu2023mme} and TextVQA~\cite{singh2019textvqa}.

\paragraph{Re-examining how these methods are evaluated.}
Recent work questions the field's evidence. Wen \etal~\cite{wen2025token} find that
random selection and plain pooling beat FastV and SparseVLM on several benchmarks, and that FLOPs mislead: SparseVLM
needs 2.8\% more FLOPs than FastV yet runs 26.8\% slower on LLaVA-NeXT-7B. Liao \etal~\cite{liao2026benchmark} show that image downsampling beats many
compression methods on benchmarks full of questions a heavily compressed model still answers. Endo \etal~\cite{endo2025feather} find that early in-LLM pruning discards most tokens from the top of the
image, a failure that localisation tasks expose and most benchmarks hide. Closest to us, Li
\etal~\cite{li2026evaluating} show that a retained-token count is a poor proxy for speed: on one GPU, methods at equal
budgets differ in end-to-end time, and VisionZip on Qwen3-VL can be slower than the unpruned model. They test the
evidence on one machine; we ask whether a published number reproduces, fits and repeats when it moves. Our random
control bears out Wen \etal only in part: on Qwen2.5-VL at 28 tokens it scores 77.18 POPE F1 against VisionZip's
74.29 (76.16 with the release's own split), but VisionZip leads at the larger budgets.

\paragraph{Methods we do not measure.}
We admit a method if it needs no training of the target VLM (a released pruner checkpoint, as OC-VTP's, is
permitted), runs no second model at inference, is publicly released, supports a fixed token budget, and targets image
VLMs. LLaVA-PruMerge~\cite{shang2025prumerge} chooses its
budget adaptively, so its token count cannot be held fixed across methods, and its efficiency figures come from a
roofline simulation~\cite{yuan2024llmviewer}, not a measurement. IF-Prune~\cite{sun2026ifprune} runs a second,
trained VLM beside the target. HoliTom~\cite{shao2025holitom} targets video LLMs. VScan~\cite{zhang2025vscan} meets
the criterion and has public code; we did not port it, to keep the number of ports manageable, and make no claim that
its costs follow from VisionZip's and FastV's, which act where it does. TopV~\cite{yang2025topv} is not among the implementations we were able to locate. Its
thesis, that earlier pruning methods are incompatible with FlashAttention~\cite{dao2022flashattention}, is the effect our attention-backend
measurements quantify, and DivPrune is our FlashAttention-compatible control.

\paragraph{How efficiency is reported.}
The papers we audit report FLOPs, token counts, or latency on one datacenter or workstation GPU.
FLOP counts and roofline models~\cite{williams2009roofline,yuan2024llmviewer} bound what an implementation could
achieve; they do not see the time the CPU spends launching GPU work, a library's choice of attention kernel, or the
temporary memory of a selection step, which are the costs we find decisive on small devices.
Benchmark suites such as MLPerf Inference~\cite{reddi2020mlperf} fix the model, the scenario and the reporting rules
so that numbers are comparable across systems; we apply that discipline to a family of methods.

\section{Experimental setup}\label{sec:setup}

\paragraph{Model, precision, methods.}
All latency grids use LLaVA-1.5-7B~\cite{liu2023improvedbaselines} (the \texttt{llava-hf} conversion, one pinned
revision) with its CLIP ViT-L/14-336 tower and 576 visual tokens. Weights are quantised to 4-bit NF4~\cite{dettmers2023qlora} with fp16
activations, which leaves every method's arithmetic untouched and lets a 7B model run on an 8\,GB board. Beside the
unpruned model we measure a seeded random drop, which isolates the token count alone, and the seven methods of
\cref{sec:related} at 192, 128 and 64 visual tokens (ToMe through an adapter that calls its own merge functions inside
CLIP). Every method runs as released, ported into one environment without changing its arithmetic; a change in the
order of a computation is reported as a separate, labelled row.

\paragraph{Devices.}
Six devices span four hardware classes (\cref{tab:devices}).
We measure each device's memory bandwidth with a 256\,MB copy; on the Orin this needs locked clocks. The Orin runs in one power mode (25\,W) throughout, checked at the start and end
of every run. The QCS6490 runs only the vision encoder, on its NPU (\cref{sec:fits}). Host CPUs differ too (the RTX 3090 in a virtual
machine with its CPU passed through, the RTX 4060 Ti pinned to efficiency cores, the A100 on the provider's CPU).

\begin{table}[t]
\centering\footnotesize
\fitwidth{\begin{tabular}{@{}llll@{}}
\toprule
device & class & memory & GB/s meas.\ (sheet) \\
\midrule
A100 (cloud)$^\ast$ & datacenter GPU & 80 GB HBM2e & 1696.7 (2039) \\
RTX 3090 & desktop GPU & 24 GB GDDR6X & 827.0 (936) \\
RTX 4060 Ti & desktop GPU & 16 GB GDDR6 & 245.3 (288) \\
RTX 3060 & desktop GPU & 12 GB GDDR6 & 332.7 (360) \\
Orin Nano & edge GPU, UMA & 8 GB LPDDR5 & 78.0 (102.4) \\
QCS6490 & edge NPU, UMA & 11 GB LPDDR5 & 11.4$^\dagger$ (25.6) \\
\bottomrule
\end{tabular}
}
\caption{The devices. Bandwidth is measured with one copy kernel (median, $n{=}50$; QCS6490 $n{=}30$); the Orin's
sheet value is computed from its memory clock. $^\dagger$QCS6490: a CPU-side
copy, not used by the cost model. UMA: memory shared with the host. $^\ast$A100: a rented container (clocks not pinnable, the
provider's host CPU), so host-bound stages describe the container, not the chip.}
\label{tab:devices}
\end{table}

\paragraph{One environment, one way of timing.}
Every method runs in one Python environment (torch 2.5.1, transformers 4.49; on the Orin, NVIDIA's torch 2.5 build
with the differences declared), recorded with every result. Each run is
timed in stages (vision encoder, token selection, prefill, decode per token), with selection timed on its own so that
no other GPU work is charged to it. Each configuration runs at batch size~1 on a fixed, seeded sample of 60 POPE~\cite{li2023pope} questions (20 per
category), decoding 32 tokens greedily:
10 warm-up iterations are discarded, and at least 50 are measured, continuing until the 95\% confidence interval of
the median is within 2\% (at most 200). In the rows we report, $n{=}50$ except for three RTX 3060 rows (60--100) and
six Orin rows at the memory edge whose first attempt failed, reported from a 10-iteration repeat (interquartile range
at most 0.1\%). We report medians and interquartile ranges, never means. GPU
clocks are locked to a level each device can sustain, except on the A100 container, where they cannot be.

\paragraph{Failed runs are kept.}
A run that runs out of memory, swaps, or is refused for lack of free memory is recorded with the stage it reached
and its memory state, and the grid continues. Configurations near the Orin's memory limit run five or ten times
(fewer for SparseVLM and ZOO-Prune's release), and their feasibility is reported as a rate.

\paragraph{When a difference counts.}
The RTX 3060, RTX 4060 Ti and Orin grids ran twice; the largest end-to-end difference between the two passes is
3.59\%. The RTX 3090 and A100 grids ran once, so we do not claim a single-run difference smaller than that, and no A100
comparison between methods crosses containers. Close
rankings use five repeats; two configurations differ only if their gap exceeds the larger of their repeat ranges.

\begin{table*}[t]
\centering\scriptsize\setlength{\tabcolsep}{6pt}
\fitwidth{\begin{tabular}{@{}lrrcrrrrrr@{}}
\toprule
 & \multicolumn{3}{c}{POPE F1 change at 64} & \multicolumn{4}{c}{end to end vs unpruned (\%)} & \multicolumn{2}{c}{Orin Nano} \\
\cmidrule(lr){2-4}\cmidrule(lr){5-8}\cmidrule(l){9-10}
method & ours & published & within 2 & RTX 3090 & RTX 4060 Ti & RTX 3060 & A100$^\dagger$ & completed & s \\
\midrule
unpruned (576) & -- & -- & -- & 1,312\,ms & 1,381\,ms & 1,422\,ms & 1,496\,ms & 1/5 & -- \\
random & -- & -- & -- & $-$7.7 & $-$12.1 & $-$27.7 & $-$1.3 & 10/10 & 5.27 \\
ToMe$^\ddagger$ & $-$1.2 & $-$33.4 & $\times$ & $-$8.1 & $-$11.6 & $-$28.4 & +2.6 & 10/10 & 5.28 \\
VisionZip & $-$7.4 & $-$8.9 & \checkmark & $-$7.8 & $-$11.8 & $-$27.6 & $-$1.1 & 10/10 & 5.30 \\
DivPrune & +0.5 & $-$0.3 & \checkmark & $-$8.2 & $-$11.9 & $-$27.7 & $-$0.5 & 10/10 & 5.29 \\
FastV$^\ddagger$ & $-$25.8 & $-$37.9 & $\times$ & $-$6.8 & $-$11.0 & $-$26.4 & $-$1.4 & 10/10 & 5.38 \\
ZOO-Prune & +0.3 & 0.0 & \checkmark & $-$2.3 & $-$1.1 & OOM & +2.3 & 0/1 & -- \\
OC-VTP & $-$8.8 & $-$5.7 & $\times$ & $-$8.2 & $-$11.7 & $-$25.5 & $-$1.6 & 8/10 & 5.29 \\
SparseVLM & $-$8.3 & $-$8.4 & \checkmark & +9.1$^\S$ & n.r. & $-$5.4$^\S$ & +13.1 & 2/3 & -- \\
\bottomrule
\end{tabular}
}
\caption{The study at 64 visual tokens. \emph{POPE F1 change}: each method's drop from its own unpruned row, ours and
as published, and whether they agree within 2 points. \emph{End to end}: latency change against unpruned on the same
device, 32-token answers; negative is faster. \emph{Orin
Nano} (minimised configuration): completed runs, swapped ones included, out of attempts, and the median latency
of a clean (unswapped) run; unpruned has none. $^\ddagger$The budget is the citing paper's adaptation, not the method's own interface. $^\S$Against an
unpruned run in the same session. $^\dagger$One rented container that timed every method; containers differ by up to
2.7$\times$. n.r.: not reported (the board was no longer available).}
\label{tab:summary}
\end{table*}

\section{Is the published number reproducible?}\label{sec:repro}

Comparison tables in this literature are partly inherited: a paper reports its own method and reprints, or
re-measures, its baselines. We checked whether those numbers come back from the released code. We audited the 21 LLaVA-1.5-7B rows of our seven methods in the main tables of SparseVLM,
VisionZip and ZOO-Prune, and OC-VTP's own rows, against our measurement of the same method and budget. Absolute accuracy shifts with the evaluation pipeline, so we compare \emph{drops}: each row's POPE F1 drop from its
own unpruned row against our drop from ours (86.02, against the published 85.9; the OC-VTP and SparseVLM checks below
use their own session's unpruned run, 85.65 and 85.92). Accuracy runs use fp16 weights, all 9,000 POPE questions and the mean of the per-category F1 scores (the SparseVLM
check runs in its own pipeline; the OC-VTP check uses pooled F1). A row
reproduces if the two drops differ by at most 2 points.
We fixed this rule before building the table, and the verdicts do not hinge on it: the adaptation rows fail at any
threshold below 12 points, and the native count is 12 of 15 at 1 point and 15 of 15 at 3.5.

\paragraph{The rows that reproduce are the ones whose code takes a budget.}
Where the released code takes a token count or ratio (DivPrune, VisionZip, ZOO-Prune, OC-VTP, SparseVLM), 14 of 15
rows reproduce, within 0.02 to 1.54 points of ours (the fifteenth, OC-VTP at 64 tokens, is 3.10 away) (\cref{tab:summary}; \cref{tab:repro} in the
supplement). Where a citing paper must decide how a token budget maps onto the method's own
settings, none of the 6 rows does: the published drops are 12.09 to 32.24 points larger than ours. ToMe is a
vision-transformer method that needs a merge schedule for every layer; FastV prunes inside the language model, so its
image-token count changes at its pruning layer $K$, which the cited rows do not state. Neither method has an
author-published LLaVA row at these budgets: ToMe's authors never ran it on a VLM, so our ToMe is itself one
adaptation. A second source, LLaVA-PruMerge~\cite{shang2025prumerge}, also prints a large ToMe drop (POPE 51.0 at a
quarter of the tokens, against 85.9). Rebuilt inside SparseVLM's own code and pipeline, ToMe in its pruned LLM
layers loses 0.0, 1.6 and 9.8 points; merging the question's tokens as well, one reading of its ``merges both modalities'',
costs a further 14 to 18 points (F1 71.70, 66.14, 58.38) and comes within 0.7, 3.3 and
5.9 points of the published drops, though with only 104, 74 and 49 visual tokens left on average. No reading we tried
reproduces all three.

\paragraph{Our ports pass their own checks.}
Run at FastV's own published setting ($K{=}3$, half the tokens kept), our FastV matches FastV's own GQA (on our
2,000-question subset) and MME numbers within 0.75 and 0.21 points, and no reading of the budget we tried (our
$K{=}2$, $K{=}1$, $K{=}3$, or a layer-averaged count) reproduces the cited rows (0 of 12). At 64 tokens our FastV answers
``yes'' to 22\% of questions, half the true rate. DivPrune's rows reproduce even when measured by a competitor, whose
code builds on DivPrune's; DivPrune's own paper reports none of our budgets. Its published POPE drops lie within
about one point of zero, where a random drop would fail all three (random's drops are 2.1, 4.7 and 9.7).

\paragraph{Reprinting carries a verdict forward unchanged.}
FastV's three rows appear identically in all three audited tables, ZOO-Prune's ToMe and unpruned rows are SparseVLM's, 28 of
28 cells across seven benchmarks, and IF-Prune's CVPR supplementary~\cite{sun2026ifprune} reprints the same rows with
small transcription differences. A row that never reproduced can thus look established by being cited.

\paragraph{One method name can mean two papers and two codes.}
SparseVLM's first preprint and its ICML version~\cite{zhang2024sparsevlm} print different numbers, and each matches a
different commit of its code. The commit we benchmark reproduces the ICML table (drops within 0.09 points in
SparseVLM's own pipeline) and misses the preprint's by up to 4.5; an earlier commit reproduces the preprint and misses
the ICML table. Both versions' text describes a rank-based token count, while the code that reproduces the ICML
numbers uses a fixed per-layer schedule. A citation of ``SparseVLM at 128 tokens'' therefore names neither a paper
version nor a code commit; we compare against the ICML version we cite.

\paragraph{One native row depends on how POPE is scored.}
OC-VTP misses at 64 tokens on POPE F1, the metric we fixed in advance, by 3.10 (our five seeds give 76.85, sd 0.17;
its printed 80.2 carries sd 2.2); on the four other
benchmarks its 64-token drop is within 2 points. OC-VTP's table does not say whether its POPE numbers are F1 or
accuracy, and under accuracy all three budgets would pass. Its own release, run with its README's settings, keeps a
median of 17.5 distinct tokens per POPE image where the paper reports 50.7 on average over its benchmarks; our port
keeps 18.0 and gives the release's answer on 49 of 50 images.

\paragraph{On other benchmarks the adapted rows still fail.}
Of the 14 native rows that reproduce on POPE and have a published value elsewhere, all 14 stay within 2.0 on
GQA~\cite{hudson2019gqa} and TextVQA~\cite{singh2019textvqa}, 11 on MMBench~\cite{liu2023mmbench} and 9 on
MME~\cite{fu2023mme} (relative drops) at fp16; at NF4, 14, 14, 2 and 4. On MMBench our drops are smaller than the published ones in all 15 native rows. On
MME the direction of the difference flips with precision: our drop is larger than the published one
in 14 of 15 native rows at fp16 and smaller in 14 of 15 at NF4. The adaptation rows fall outside 2.0 on every
benchmark. MME and TextVQA use LLaVA's own conversation template; with the \texttt{llava-hf} template the unpruned
model missed the published MME and TextVQA rows, a check we ran before any method (\cref{sec:supp-acc}).

\section{Does the implementation fit?}\label{sec:fits}

Whether a method helps on a given device depends on its released implementation: how much memory it needs, how long
its selection takes, and which library it runs on.

\paragraph{Memory belongs to the implementation.}
ZOO-Prune's released selection step compares every pair of the 576 projected visual features at once, which builds a
$576{\times}576{\times}4096$ fp16 intermediate; the step peaks 9,215\,MiB above its baseline at every budget.
Computing the same comparisons 16 rows at a time gives bit-identical similarities and identical selections, and the
peak falls 7.2$\times$ to 1,284\,MiB. The released order runs out of
memory inside selection on the RTX 3060 at every budget, while the reordered one runs there; on the Orin both run out
of memory inside selection in every attempt. With the PyTorch allocator mode that ZOO-Prune's own run script switches on
(we use it for no method), both versions still run out of memory inside selection on the Orin, in all 30 attempts. The step's pairwise comparison alone peaks at the same 7,779\,MiB under torch 2.1.2, the version
ZOO-Prune pins, as under our 2.5.1, and on the RTX 3060 the failing request, 2.53\,GiB on top of 10.35\,GiB allocated
of 11.63\,GiB, exceeds the card whatever the allocator does. VisionZip shows the same pattern on a smaller scale: its release keeps the attention maps of all
24 ViT layers but reads only one, which puts its peak 256\,MiB above the random control's; keeping only the map it
reads selects identically and lowers the run's peak by 244\,MiB.

\paragraph{On an 8\,GB shared-memory board, feasibility is a rate.}
On the Orin Nano, unpruned LLaVA-1.5-7B NF4 has no clean run: four of five attempts run out of memory in the first
pass through the language model (\cref{fig:teaser}, panel 2). Several pruned configurations sit at the edge and
succeed on some attempts and not others (\cref{tab:summary}). Even loading depends on the implementation: the
standard loader fails with 3.5\,GB nominally free, all of it the cache of the checkpoint file itself, and a loader
that bounds that cache succeeds (\cref{sec:supp-loader}).

\paragraph{What pruning saves depends on the answer length.}
For most methods selection is cheap. On the RTX 3090, DivPrune's sequential selection costs 17--46$\times$ the random
control's, yet only 4--11\,ms, and on every device at most 1.1\% of end-to-end time; ZOO-Prune's is the
exception, 327--400$\times$, 81--97\,ms there and 153--170\,ms on the RTX 4060 Ti. DivPrune's own claim, a much faster prefill,
holds: at 64 tokens its prefill plus selection is 56--61\% faster than unpruned prefill on the desktop GPUs. What
decides the end-to-end saving is how long the answer is. Our timing protocol generates 32 tokens, and at batch
size~1 decoding them is 65--86\% of unpruned end-to-end latency on the desktop GPUs. Pruning 576 to 64 tokens
therefore saves 7--27\% of the summed stage times (RTX 3090 7--8\%, RTX 4060 Ti 11--12\%, RTX 3060 26--27\%;
for random, ToMe, VisionZip, DivPrune, FastV and OC-VTP; their measured end-to-end medians in \cref{tab:summary}
give 6.8--28.4\%); on the Orin no saving
against unpruned is defined, and 192 to 64 tokens saves about 7\%. For a one-word answer, such as POPE's yes or no (prefill plus one decode step),
the same recorded stages give 43--57\% (RTX 3090 43--49\%, RTX 4060 Ti 46--49\%, RTX 3060 53--57\%).
Eight containers, each a request for an A100 80GB (served as
SXM4 or PCIe), measured unpruned LLaVA-1.5-7B NF4 at 736 to 1,972\,ms end to end, with decode per token, which depends
on how fast the host launches GPU work, ranging from 20.2 to 57.7\,ms. The RTX 3090 (1,312\,ms) is faster than three
of them and slower than five. Within a container, the best method at 64 tokens saved 1.6\% (the container of \cref{tab:summary}) to 10.0\% over
unpruned, but within one container two variants with identical selections differ by up to 6.5\%, as much as the
methods do, so a single container cannot order them.

\paragraph{Some methods cost more time than they save.}
Whether SparseVLM saves time depends on the device. For our 32-token answers it is slower than not pruning by
9--10\% on the RTX 3090 and by 13--14\% in an A100 container, where it is the slowest of all methods at every budget;
on the Orin it is 30\% slower than random pruning at the same budget (one clean run per budget), and at 64 tokens it swapped or ran out of
memory on every attempt. On the RTX 3060 it is not slower: within 1.7\% of unpruned at 192 and 128 tokens and 5.4\%
faster at 64, because its faster prefill (186--270 against 459\,ms) pays for its slower decode (35 against 29\,ms
per token). On the RTX 3090 its prefill is faster too (92--124 against 177\,ms), so it beats unpruned for answers of
up to 9--13 tokens; in the A100 container of \cref{tab:summary} it is not (79--84 against
79\,ms), and in another it is (60--68 against 78\,ms). Every decode token is slower (RTX 3090: 40 against
35\,ms), because the pinned commit computes attention with its own Python routine in every layer at every step. The authors' own code agrees: in their environment (RTX 3090, fp16, 32 tokens) the release we
pin is 26--30\% slower than plain LLaVA (our port, 31--34\% against our unpruned), and the branch they link to the
ICML paper, which runs FlashAttention-2 in every layer, is 19--24\% slower; for one-token answers both are 26--50\%
faster. Other methods pay smaller costs, which also vary by device. FastV's one layer that must expose its attention weights
runs at every step, as in its release; it costs at most 0.35\,ms per prefill and 2\% of end to end. VisionZip's and
OC-VTP's encoders run the slower attention path in every layer; VisionZip's adds 4.1--4.2\,ms over the random
control's encoder on the RTX 3090, 5.4--5.5\,ms on the RTX 3060 and 36.8\,ms (+50\%) on the Orin. ZOO-Prune at 192
and 128 tokens is slower than unpruned on the RTX 4060 Ti (+3.1 and +1.2\%), above that device's pass-to-pass
difference (0.64\%), with both passes agreeing (+3.1/+3.2 and +1.1/+1.3\%). ToMe's merging runs inside the vision
encoder and makes the encoder slower than the unmodified one on four of five devices (A100 13.8 to 35.9\,ms,
RTX 3090 9.0 to 22.7, RTX 4060 Ti 13.6 to 20.9, Orin 73.2--74.1 to 83.5--87.9; on the RTX 3060 it is faster, 23.6 to
17.8--20.8). ToMe's own implementation shows the same at batch size 1: on a timm ViT-L/14 at 336 pixels its merging
takes the encoder from 8.2 to 21.6--22.5\,ms on the RTX 3090.

\paragraph{Rankings largely agree across devices.}
Because decode dominates our 32-token protocol, end-to-end method rankings largely agree between devices (Kendall
$\tau_b$ 0.71--0.89, measured ties entered; \cref{tab:ranking} in the supplement), from 0.71
between the RTX 3090 and the Orin to 0.89 between the RTX 4060 Ti and the Orin. Agreement is weaker on the prefill
path (0.55--0.87), where the methods actually differ, and lowest again between the RTX 3090 and the Orin. On the rented A100, single containers do not resolve the order.

\paragraph{A library detail can reorder the methods.}
On Qwen2.5-VL-3B~\cite{bai2025qwen25vl}, transformers 4.49 hands the vision encoder's attention its inputs without a
batch dimension, and PyTorch then falls back to its slow, exact fp32 attention path over the full masked sequence.
Adding the batch dimension, and nothing else, makes the encoder 2.0$\times$ faster at 256 tokens and 3.7$\times$ at
1024 on the RTX 4060 Ti. VisionZip's released encoder uses the plain attention path in our default setup, which never
takes that fallback, so this library detail was its entire Qwen speed lead: at 1024 tokens it goes from 759\,ms faster
than the random control to 707\,ms slower. Given its own FlashAttention-2 path, and every other method the same fast
attention, the order changes again. On the RTX 3090 at 1024 tokens, VisionZip (1,682--1,713\,ms; 1,669--1,689 with
the release's per-step cache flush), random, DivPrune and FastV (1,644--1,677\,ms) lie within 4.2\% of one another;
unpruned (1,745\,ms) and ToMe, whose merging cannot use that attention path (1,760--1,782\,ms on its fastest), are
up to 8\% behind them. VisionZip's fast path, run with one package beyond our environment, gives 1,491--1,499 of 1,500
answers identical to its plain one, and the cache flush, which our decode loop omits, changes its plain-path rows by
at most 1.2\%. On the Orin the batch-dimension fallback costs 1.24$\times$. The method ranking a reader observes
depends on their library version as well as their hardware (\cref{sec:supp-qwen}). On the QCS6490 NPU, only ToMe
compiles to the fixed-shape graph the NPU requires, and after the NPU's quantisation calibration its merges stop
depending on the image: the compiled encoder is unusable at every budget (POPE F1 6.0, 5.8 and 18.5 at 192, 128
and 64 tokens). The
released VisionZip and OC-VTP implementations do not export (\cref{sec:supp-npu}).

\section{Is the selection deterministic?}\label{sec:determinism}

Token reduction makes discrete choices, such as ToMe's pairing of similar tokens or ZOO-Prune's greedy selection, among nearly equal scores, where a
difference in the last bit of a number can flip a choice that every later layer inherits. The \emph{number} of tokens never
changes: every method that prunes before the language model lands exactly on its budget, which we check on every
run (FastV and SparseVLM prune inside the language model, on their own schedules). Which tokens are kept varies in two
distinct ways (\cref{fig:teaser}, panel 3).

\paragraph{Run to run, inside the method's own computation.}
ToMe's release adds up merged tokens with GPU atomic additions, whose order varies between runs, so its fp16 sums
differ slightly each time. On an RTX 3060 (NF4), two runs differ in 41.3, 54.5 and 73.9\% of merged groups at 192, 128 and 64
tokens. Over ten runs of ToMe@64 on the same 1,500 POPE questions, F1 spans 82.47--84.32 (range 1.85), while unpruned
gives the same F1 every time on that GPU. Any comparison with ToMe closer than that range is inside ToMe's own noise.
The cause is PyTorch's default kernels, not the method: with PyTorch's deterministic mode switched on, two fp16 runs on an
RTX 3090 produce identical merges on all 1,500 questions, where two default runs differ in 40--72\% of merged groups.
The release runs under the defaults; we did not measure the latency cost of deterministic mode.

\paragraph{Across hardware, even when each run repeats.}
ZOO-Prune's release draws its random perturbation directions without a seed, so its selections change from run to
run; we seed them per question. Seeded, it selects identical tokens on all 1,500 questions run to run on one GPU, and
on none of them between an RTX 3060 and an RTX 3090 of the same architecture: the selections overlap 88.3, 83.1 and
76.4\% at 192, 128 and 64 tokens (share of kept tokens in common; chance gives 33, 22 and 11\%), and 88.5, 83.4 and 77.1\% with bit-identical directions drawn on the CPU. The
release's fp16 finite difference amplifies tiny differences: subtracting two fp16 projections of a feature perturbed
by $\pm0.01$ cancels most significant bits, so last-bit differences between GPUs become percent-level score
differences. Computing that difference in fp32, as a diagnostic,
raises the overlap between an RTX 3060 and an RTX 4060 Ti from 86.6--93.3\% to 99.7--99.8\%. DivPrune shows that no
such amplifier is needed: it has no random draw and reads only the image. On the 482 distinct images behind those
questions it selects identically in two runs on an RTX 3090 on every image, yet identically on only 2, 10 and 28 of
them between that GPU and an A100 (overlap 91.3, 87.9 and 84.5\%), because its greedy max--min selection runs over
features and cosine distances that the two GPUs compute differently in the last bits. Even NF4 quantisation of the
same checkpoint differs: the RTX 3060's file differs from the RTX 3090's and RTX 4060 Ti's in the double-quantisation
offsets of 31 of 224 modules.

\paragraph{Aggregate accuracy agrees where we tested it.}
The selections differ, but the answers that matter in aggregate do not. DivPrune@64 scores 84.11 F1 on the RTX 3090
and 84.26 on both the Orin and the A100, with 95\% intervals of the difference containing zero. On an Orin Nano and
an RTX 3090, ToMe@64 scores F1 84.07 and 83.73 on the same 1,500 questions (McNemar test on per-question correctness, $p{=}0.75$;
paired-bootstrap 95\% CI of the F1 difference $[-1.11, 1.76]$). Its 90 differing answers are within what one GPU
produces against itself: two runs on the RTX 3060 differ in 62 to 96 answers (10 runs, 45 pairs, median 80). ZOO-Prune, whose selections diverge most, was not tested for accuracy across GPUs. Bit-exact
selections do not transfer across devices; in both configurations we tested, accuracy agreed within the measured
spread.

\section{A device-conditioned cost model, and measure-then-select}\label{sec:costmodel}

\paragraph{The model.}
Latency is predicted per stage (vision, selection, prefill, decode) from the configuration's shapes and the device's
measured characteristics. One term is a roofline (FLOPs and bytes over the device's measured throughput and
bandwidth); the other is the CPU's cost of driving the GPU (launches and synchronisations counted from one profiled
forward pass, times the measured cost per launch). The two overlap; each device has one fitted efficiency factor. The model was frozen before the tests below (bar a later RTX 3090 fix, in the supplement).

\begin{figure}[t]
\centering
\includegraphics[width=0.5\linewidth]{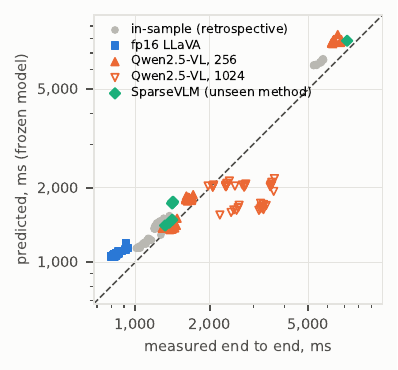}
\caption{Predicted vs measured end-to-end latency (stage sum), all devices pooled, log--log, with $y{=}x$: in-sample
LLaVA NF4 rows and the prospective tests; the A100 test is in the text, per-device panels in the supplement
(\cref{fig:supp-costmodel_pred_vs_obs}).}
\label{fig:costmodel}
\end{figure}

\paragraph{Registered tests.}
Each prediction, and the rule that would reject it, was written down before its measurement existed, and nothing was
refit after scoring: a stage passes if its median error is at most twice the device's in-sample median, and the rank
test if Kendall $\tau$ exceeds $2\tau_\mathrm{in}{-}1$. \emph{Across precision} (fp16 LLaVA on the RTX 3090, with the model fitted on NF4): the rank
test passes ($\tau$ 0.805), decode is rejected by 0.3 points, and end-to-end time is over-predicted on every row
by 22--32\%. \emph{Across methods} (SparseVLM, on which the model
was never fitted): the registered rank test, which mixes its three rows into each device's fitted rows, passes on the RTX 3090,
RTX 3060 and Orin (on SparseVLM's own pairs, computed after the fact: $\tau$ 1.00, 0.97, 1.00), and 7 of 9 stage
tests pass (the Orin's on one row). \emph{Across model implementations} (Qwen2.5-VL): the rank test is rejected in 6 of 7
device-resolution cells, while decode stays within tolerance in all 7 (\cref{fig:costmodel}). \emph{Across devices}
(a rented A100 the model had never seen, its efficiency factor set by a leave-one-device-out rule): in the container
we measured, the slowest of the eight we rented, end-to-end error is 13.6\% at NF4 and 18.7\% at fp16, within
tolerance; its one per-device estimate misses the other seven containers' unpruned runs by 46--197\%. The rank test
is rejected at both precisions, and so is fp16 prefill, but 94\% of that container's method pairs differ by less
than our 3.6\% single-run threshold. Across all eight containers the same unpruned run took 736 to 1,972\,ms
(2.7$\times$). The failures are informative: the Qwen misses fall in prefill (6 of 7
cells) and vision (4 of 7), and diagnosing the vision misses found the slow attention fallback of
\cref{sec:fits}, which no FLOP or launch count sees.

\paragraph{Measure-then-select.}
Within LLaVA, re-estimating its one fitted factor without a device or a method changes its accuracy little (end-to-end error 9--20\%, rank
$\tau_b$ 0.70--0.90, retrospective), so it is a good screen, not the final word: selection on a new device is a short
per-stage measurement of each candidate, with feasibility taken from measurement. With the rule fixed in advance, we tested retrospectively what a
choice made on one GPU loses on another: at an accuracy floor of unpruned minus 2 F1, a choice
transferred to another GPU costs at most about 1\% latency, within single-run noise, whenever it runs on the target, across the 12 ordered pairs of the RTX 3090, 4060 Ti, 3060 and Orin. Feasibility transfers
less well: 4 of the RTX 3090's 12 qualifying candidates never run cleanly on the Orin (unpruned and ZOO-Prune), and two
more, ToMe@64 (the RTX 3060's choice) and OC-VTP@192, swap on some attempts. Choosing by published accuracy picks ZOO-Prune where it fits, at
6--17\% more latency for at most 0.8 F1, and it does not fit on the RTX 3060 or the Orin.

\section{Discussion and limitations}\label{sec:discussion}
\paragraph{What a comparison row should carry.}
Each failure we found was invisible in the published number, visible in the release. A row is reproducible when it
names the code commit, paper version, budget mapping and attention backend; deployable when it gives each stage's peak
memory and the decode length behind its latency; interpretable when it gives the spread over repeated runs and
whether selection is deterministic.

\paragraph{What a practitioner should do.}
A ranking from one owned GPU is a reasonable prior for another at batch size~1; feasibility is not, and on an
8\,GB board a short per-stage measurement on the target, screened by our cost model, settles it.

\paragraph{Limitations.}
Our datacenter GPU is a rented A100 whose clocks and host CPU we did not control; its host-bound latencies varied 2.7$\times$ between containers. Latency grids use LLaVA-1.5-7B at batch size~1 with 32 decode tokens; Qwen2.5-VL-3B tests transfer (accuracy on
POPE only). Accuracy is measured on one device per precision; its transfer was tested on two configurations
(\cref{sec:determinism}). We named the native and adaptation groups after seeing the
ToMe and FastV results, and the six adaptation rows come from one source table; with seven methods the split carries
no significance claim (Fisher's exact test over methods, 4 of 5 against 0 of 2, $p{=}0.14$). The 14 of 15
also rests on comparing SparseVLM with its ICML version, a reference changed after our first analysis; against its
preprint, 12 of 15 reproduce (13 in our pipeline). Two registered thresholds and two readings also changed after
seeing data (\cref{sec:supp-protocol,sec:supp-limitations}).

\section*{LLM Usage Statement}
We used LLM-based tools, namely Claude (Anthropic), Gemini (Google)
and Google's AI-assisted search, at several stages of this work.
\emph{Research and literature.} The tools helped us survey the
literature on visual-token pruning, summarize the contributions of
the methods we study, and identify an under-explored direction. They
also helped us understand differences between hardware and library
versions when building our benchmarking harness. They also helped us draft the related work texts.
\emph{Code and experiments.} Repository-scanning agents helped us
understand the released code of the evaluated methods. LLM agents
generated experiment and harness code under the authors' supervision.
\emph{Analysis and writing.} We discussed results extensively with
LLM agents, which helped us formulate the contributions and
conclusions. LLM agents generated draft text for manuscript sections,
which the authors proofread and edited. Agents also produced
figures and diagrams.
We additionally gave the manuscript to Claude and Gemini to obtain
reviewer-style feedback. No LLMs were used for data creation or
annotation.

{
    \small
    \bibliographystyle{plainnat}
    \bibliography{refs}
}
\clearpage
\begin{center}\Large\textbf{\thetitle}\\\vspace{0.5em}Supplementary Material\\\vspace{1.0em}\end{center}
\appendix

\FloatBarrier
\section{Measurement protocol}\label{sec:supp-protocol}
\subsection{Model, precision and reducers}
\emph{The measurement tracks named in this supplement.} Track A: the LLaVA-1.5-7B NF4 latency grid on every GPU. Track B: the same grid in fp16 on the RTX 3090 (and in one A100 container, for the cost model's cross-device test). Track D: Qwen2.5-VL-3B. Track E: the vision encoder on the QCS6490 NPU. Track F: sustained load (thermal drift). There is no Track C.

All Track A measurements use \textbf{LLaVA-1.5-7B} (\texttt{llava-hf/\allowbreak{}llava-1.5-7b-hf}, pinned revision \texttt{b234b804}) with the CLIP ViT-L/14-336 vision tower. The model is quantised to \textbf{weight-only 4-bit NF4} (bitsandbytes 0.45.3, double quantisation); activations stay fp16. The vision tower and multimodal projector are kept in fp16. Weight-only quantisation is \emph{method-transparent}: every reducer runs unmodified on the same activations.

\textbf{One checkpoint everywhere.} NF4 is not quantised on load. Every device loads the same pre-quantised file: sha256 \texttt{82cf3886\dots{}}, 4,516,139,793 bytes, re-sharded deterministically into 11 whole-module shards of $\le$ 472 MB with a committed manifest (sha256 \texttt{77122cb2\dots{}}). Every load verifies the file against its manifest. This choice is forced by a measurement (Sec. H): quantising the same checkpoint on two GPUs of the \emph{same} compute capability yields different double-quantisation offsets, in 31 of 224 modules. Per-device quantisation would have measured a slightly different model on each device.

Reducers, with budgets \{192, 128, 64\} of 576 visual tokens:

\begin{itemize}[leftmargin=*,itemsep=1pt,topsep=2pt]
\item \texttt{unpruned};
\item \texttt{random} (seeded uniform drop at the projector output, the token-count control);
\item \emph{Seeding (our addition):} every stochastic reducer (\texttt{random}, ZOO-Prune's perturbation directions, OC-VTP's slot initialisation) is seeded \textbf{per question} with the question's index in the fixed sample. The released code does not do this; it makes every run reproducible and lets a seed offset draw fresh randomness (ZOO-Prune's 3-seed spread).
\item \texttt{tome} (our CLIP adapter of ToMe's own merge kernels, which are byte-identical to upstream). ToMe's authors never ran it on a VLM, so this adapter is itself an adaptation. It merges in CLIP layers 0--22 (LLaVA reads layer 22's output and drops CLS, which is protected from merging), with a constant number of merges per layer and the remainder on the last merging layer, so the count LLaVA sees is exactly the budget. A labelled variant that spreads the remainder over the first layers instead moves POPE F1 by $-$0.48 / +0.05 / +0.34 at 192 / 128 / 64, so this choice does not explain the gap to the published ToMe rows. Tokens reach the LLM in the order ToMe's released merge produces them (unmerged tokens, then merged groups), not in raster order;
\item \texttt{visionzip}: as released. Each contextual token is its anchor token plus the mean of the tokens merged into it, as the code computes it (the paper's Algorithm 2 describes an average);
\item \texttt{fastv}: FastV's own llava-hf integration (a transformers 4.39 fork in FastV's repository, the version with a KV cache; its README notes it diverges slightly from the original code), ported to transformers 4.49. It ranks image tokens by the attention of the \emph{last} token at layer K, as every released version of FastV's code does (the paper's text describes an average over all tokens). FastV's original code runs every layer in eager attention; we run SDPA, as for unpruned, with the one layer FastV reads switched to eager, and that layer stays eager on every decode step as in the fork. K = 2 and keep = budget (the fork's default); other readings are labelled variants;
\item \texttt{divprune}, \texttt{zoo\_prune}, plus \texttt{zoo\_prune\_memopt} (labelled; see Sec. D). ZOO-Prune runs with its published m = 64 directions and step 0.01, and with the full projector its LLaVA-1.5 release uses (the low-rank projector of its LLaVA-NeXT experiments is commented out in that release), so its own ``2.30$\times$ faster'' figure, measured on LLaVA-NeXT, is not comparable to our numbers;
\item \texttt{oc\_vtp};
\item \texttt{sparsevlm}: commit \texttt{a9e71427} in its default setting (the authors' ``v1.5'' logic, the code that reproduces the ICML 2025 table; the same commit also holds SparseVLM+, behind a switch we leave off), ported to transformers 4.49; its attention layers read rotary cos/sin from a table built once by the model's own rotary module, the pattern of the release (bitwise identical to computing them per call). Its budget is a layer average (192 keeps 300 / 200 / 110 visual tokens after LLM layers 2 / 6 / 15, plus recycled clusters). Timed on the RTX 3090, the RTX 3060, the Orin and an A100 container; not on the RTX 4060 Ti, which was unavailable then. Its accuracy is compared with the ICML table. On the Orin its 64-token row sits at the memory edge. \emph{Against the release in its own environment:} on the RTX 3090 at fp16 and 32 tokens, the release (torch 2.1.2, transformers 4.37.2) is 25.7--29.6 \% slower than plain LLaVA, and our port 30.7--34.2 \% slower than our unpruned; per decode step the two launch the same work (1,613 and 1,640 kernels, 64 and 66 host syncs). The authors' ICML branch (\texttt{v1.5}, FlashAttention-2 in every layer) is 18.7--24.0 \% slower than plain LLaVA at 32 tokens and 31.7--49.6 \% faster at one token; the release we pin, 26.1--45.9 \% faster at one token.
\end{itemize}
\emph{Units:} every memory figure the harness records is in MiB (1024 $\times$ 1024 bytes), labelled MB in the records.

Every baseline runs \textbf{as released}: no vectorising, fusing or repairing. A changed evaluation order appears only as a separately labelled row.

\subsection{Devices}
\begin{center}\footnotesize
\begin{tabularx}{\linewidth}{@{}>{\raggedright\arraybackslash}X>{\raggedright\arraybackslash}X>{\raggedright\arraybackslash}X>{\raggedright\arraybackslash}X>{\raggedright\arraybackslash}X>{\raggedright\arraybackslash}X@{}}
\toprule
device & class & memory & bandwidth (measured / datasheet) & compute cap. & role \\
\midrule
A100 80 GB (rented container) & datacenter GPU & 80 GB HBM2e & \textbf{1,696.7} / 2,039 GB/s & 8.0 & Track A / B grid; repeats \\
RTX 3090 24 GB & desktop dGPU (high-bandwidth reference) & 24 GB GDDR6X & \textbf{827.0} / 936 GB/s & 8.6 & accuracy campaign; Track A \\
RTX 4060 Ti 16 GB & desktop dGPU & 16 GB GDDR6 & \textbf{245.3} / 288 GB/s & 8.9 & Track A \\
RTX 3060 12 GB & desktop dGPU & 12 GB GDDR6 & \textbf{332.7} / 360 GB/s & 8.6 & Track A \\
Jetson Orin Nano 8 GB (Super, 25 W) & edge GPU, unified memory & 8 GB LPDDR5 (budget 6.5 GB) & \textbf{78.0} / 102.4 GB/s & 8.7 & Track A \\
Dragonwing RB3 Gen 2 (QCS6490) & edge NPU (Hexagon v68), unified memory & 11 GB LPDDR5 & 11.4 (CPU-side copy proxy) / 25.6 GB/s & --- & Track E (vision encoder only) \\
\bottomrule
\end{tabularx}
\end{center}
\begin{itemize}[leftmargin=*,itemsep=1pt,topsep=2pt]
\item \emph{Bandwidth} is measured, never taken from a datasheet (GPUs: 256 MB fp16 copy kernel, n = 50, median; QCS6490: a STREAM-style 256 MB CPU copy on all eight cores, n = 30, median).
\item \emph{Host CPUs differ,} and host-bound stages (decode per token, sequential selection) depend on them: the RTX 3090 runs in a virtual machine (10 vCPUs, host CPU passed through; its first Track A pass used a generic virtual CPU), every RTX 4060 Ti measurement is pinned to the host's efficiency cores (16--31), the RTX 3060 runs on bare metal, and the A100 container runs on the provider's CPU, whose model is not exposed.
\item \emph{The Orin's figure} uses pinned clocks (GPU 918 MHz, EMC 3,199 MHz, verified before and after). Unpinned, the EMC governor moves between 2,133 and 3,199 MHz, and the same benchmark returned 59.1 and 69.5 GB/s. Pinning is required on this class.
\item \emph{The ladder} spans 21.8$\times$ in measured bandwidth across the five GPUs (78.0 to 1,696.7 GB/s). The QCS6490's only measured figure is a CPU-side copy proxy (11.4 GB/s), kept in its own field and never fed into the cost model. No NPU-side bandwidth was measured, so no ratio is quoted for it.
\item \textbf{Power mode:} the Orin runs in \texttt{nvpmodel} mode 1 / 25 W for the whole study. It is asserted by name and id at the start and end of every run. MAXN SUPER is uncapped, and its sustained clocks would describe our cooler and room rather than the device.
\end{itemize}
\subsection{One software environment}
\begin{itemize}[leftmargin=*,itemsep=1pt,topsep=2pt]
\item \emph{x86 hosts:} one Python environment (Python 3.10, torch 2.5.1+cu124, transformers 4.49.0, accelerate 1.4.0, safetensors 0.8.0, NumPy 1.26.4), installed from a hashed lockfile (sha256 \texttt{aa2c777d\dots{}}). The lockfile hash is recorded in every result.
\item \emph{The Orin:} there are no aarch64 sm\_87 wheels for some packages, so the Orin's lock is derived from the same lock through a \textbf{declared divergence table}. Every divergence is typed:
\begin{itemize}[leftmargin=*,itemsep=1pt,topsep=2pt]
\item \emph{replaced:} torch is NVIDIA's JetPack build 2.5.0a0+nv24.08, the same 2.5 minor;
\item \emph{absent:} torchvision, timm, triton;
\item \emph{source build:} bitsandbytes 0.45.3 from its release tag, for sm\_87;
\item \emph{configuration:} below.
\end{itemize}
\item \emph{Drift check:} run as a pre-commit hook and at harness start. It compares the installed site-packages against the lock plus the table.
\item \emph{Image preprocessing:} pinned identically on every device: LLaVA's \texttt{expand2square}, with transformers' PIL/NumPy \texttt{CLIPImageProcessor} (\texttt{use\_fast=False}) asserted at load. Removing torchvision on the Orin could otherwise have changed preprocessing. Preprocessed pixels are \textbf{bit-identical} across devices (Sec. A.10).
\end{itemize}
\subsection{Stated device configuration (the Orin)}
The board is configured as a dedicated inference device. The desktop environment (gdm3), container runtimes (docker, containerd), snap and print services are disabled. The harness refuses to measure if any of them is active. The comparison runs (\texttt{unminimised}) re-enable the services as shipped and \emph{require} them to be active.

On the unified-memory class only, the page cache is dropped before the model load and before every measured run. This is for \textbf{reproducibility, not headroom}: without it, run N's free memory depends on run N$-$1's file I/O. Free, available and cached memory are recorded at the start and end of every run.

\subsection{Timing}
\begin{itemize}[leftmargin=*,itemsep=1pt,topsep=2pt]
\item \emph{Clocks:} each measured region is timed with CUDA event pairs (primary) and \texttt{perf\_counter\_ns} (secondary). Their difference is recorded as host-dispatch overhead.
\item \emph{Stages:} image preprocessing, vision encoder, reduction (selection), projector, prefill (time to first token), decode per token, and end to end. Every stage boundary synchronises, so asynchronous kernel time is never attributed to the wrong stage. \texttt{t\_reduction\_select} wraps only the reducer's selection logic, and is how the selection tax is measured.
\item \emph{Workload:} a fixed, seeded, stratified POPE sample (20 questions per category), cycled. Batch size 1. Greedy decoding of 32 tokens with EOS ignored, so every configuration decodes the same length.
\item \emph{Sampling:} 10 warm-up iterations are discarded. Then 50 are measured, or more, until the 95\% CI of the median is within 2\%, capped at 200. In the rows the paper's figures and tables use, n = 50 except three RTX 3060 rows (SparseVLM@192 80, VisionZip-memopt@192 60 and @64 100) and six Orin rows at the memory edge whose first attempt failed (OC-VTP@192 and @128, ToMe@64, VisionZip@128 and @64, VisionZip-memopt@192), which come from a repeat run at 10 measured iterations with an e2e IQR of at most 0.1 \%.
\item \textbf{Reporting: median, p25, p75, min, max and n. Never a mean.}
\item \emph{Run-to-run variation.} A row's IQR describes variation \textbf{within} one run. It understates variation \textbf{between} independent runs, so we report which rows have repeats:
\begin{itemize}[leftmargin=*,itemsep=1pt,topsep=2pt]
\item \textbf{QCS6490 (NPU):} every row is run 5 times from idle and reported as the median of run medians with the range. Within one session a row's five runs span 0.4--3.7 \%; across sessions (two days, a reboot) unpruned spans $\sim$6.5 \% (560.4--596.8 ms over 21 runs). Both are wider than a typical single run's IQR.
\item \textbf{Track A on the 3060, 4060 Ti and Orin:} two independent passes per configuration. The pass-to-pass difference in e2e median is 0.30 \% / 0.30 \% / 0.04 \% (median over configurations), max 3.59 \% / 0.64 \% / 2.19 \%.
\item \textbf{Five repeats at 64 tokens (close rankings):} the 64-token rows were re-run five times on the RTX 3090, RTX 4060 Ti and Orin, and on the A100 once per container in five containers. Two configurations are ranked apart only if their gap exceeds the larger of their two repeat ranges; otherwise they are a measured tie (Tab. 9). The RTX 3060 has no five-repeat data.
\item \textbf{RTX 3090 and A100 grids, Tracks B and D, and the diagnostic rows:} otherwise single runs (on the A100, one container per grid; methods are compared only within a container). The 3090's earlier Track A pass ran under a different VM CPU model; it is the host-passthrough natural experiment, not a repeat. For these rows the IQR is within-run only. A difference between two such rows smaller than the largest pass-to-pass difference above ($\sim$3.6 \% on a GPU) is not claimed.
\end{itemize}
\item \emph{Eager-attention time} (\texttt{t\_eager\_attention\_ms}, \texttt{eager\_attention\_frac}: the summed CUDA-event time of the attention modules that run eager) is read by forward hooks on those modules. The hooks cost host time: on the RTX 3090, $\sim$0.1 ms per hooked call, i.e. $\sim$3 ms on a 24-layer encoder and $\sim$3 ms per decode token over 32 LLM layers. SparseVLM's times are therefore measured without the hooks (its eager share comes from a separate instrumented pass), and so is every encoder-stage time we quote for VisionZip and OC-VTP. The other rows of VisionZip, OC-VTP and FastV on the desktop GPUs and the A100 were timed with the hooks on; end to end this is not measurable ($-$2.0 to +0.2 \% against hook-free runs, within the session spread of a method without hooks). Rows timed before the hooks were added (the earlier Track A passes, all Track D) carry the field as \texttt{null}. The backend is recorded and asserted on every row (requested, resolved, forced by the reducer). For Qwen, its cost is measured by the counterfactual, which swaps only the attention path. The eager share the paper quotes for FastV (at most 2 \% of e2e) is read from the records that carry the field: their per-row medians span 1.6--2.2 \% (largest 2.15 \%, RTX 3090 at 64 tokens; median over rows 1.9 \%).
\end{itemize}
\subsection{Pre-run guards (every measured run)}
A run starts only if all of these hold. A refusal is itself a record (\texttt{status = GUARD\_REFUSED}, with the reason and the memory state) and is retried.

\begin{center}\footnotesize
\begin{tabularx}{\linewidth}{@{}>{\raggedright\arraybackslash}X>{\raggedright\arraybackslash}X>{\raggedright\arraybackslash}X@{}}
\toprule
guard & condition & rationale \\
\midrule
Power mode & Orin in nvpmodel 1 / 25 W, start and end & a silent mode change would contaminate every later run \\
Forbidden services & none of the stated configuration's disabled services active & desktop/container daemons compete for memory and CPU \\
GPU contention & no foreign compute process (display processes allow-listed); GPU utilisation $\le$ 10\% for 3 consecutive samples & contention corrupted two timing tests during development \\
Host memory & no page swapped in or out in a 3 s window; MemAvailable $\ge$ 2 GB on dGPU hosts & a host-memory job beside a sweep perturbs it through paging \\
GPU temperature (RTX 4060 Ti only) & start at $\le$ 51 $^\circ$C (calibrated idle 47--48 $^\circ$C + 3 $^\circ$C), waiting up to 900 s for cooldown & the host is shared with other use; the temperature at the gate and the wait are in every record \\
Clock pinning (dGPUs) & lock to the \emph{measured} sustained-load floor (lowest SM clock over the last 20 s of a 30 s GEMM), verified within $\pm$15 MHz under load, released afterwards & the cards expose no sustainable rated clock; a lock above the power-limited floor is not a lock \\
\bottomrule
\end{tabularx}
\end{center}
\textbf{Runs start only after 3 s of swap quiescence.} On the Orin this can select starts with more free memory, and starting headroom is what predicted unpruned success (1,146 MB MemAvailable for the one completion vs 757--965 MB for the four OOMs). The gate can therefore make the Orin look slightly more feasible than an ungated deployment. The feasibility figure (Fig. 4, Sec. D) shows the refusal count per configuration and every attempt's starting MemAvailable.

Clock pinning, re-measured per sweep attempt, gave locks of 1,920--1,935 MHz on the RTX 3090 (1,935 MHz for its host-passthrough Track A pass), 1,927--1,950 MHz on the RTX 3060 and 2,715--2,730 MHz on the RTX 4060 Ti. The actual clock is recorded in every record. Track F (sustained load) runs unpinned by design.

\subsection{Memory}
\begin{itemize}[leftmargin=*,itemsep=1pt,topsep=2pt]
\item \emph{Torch counters:} allocated and reserved peaks, globally and per stage, reset before each measured region. The reserved--allocated gap is fragmentation.
\item \emph{Unified memory:} on the Orin, CUDA counters are not the whole story. \texttt{/\allowbreak{}proc/\allowbreak{}meminfo} and tegrastats are sampled at 100 ms for the system-wide peak.
\item \emph{Swap:}
\begin{itemize}[leftmargin=*,itemsep=1pt,topsep=2pt]
\item our process's VmSwap rising inside the window \textbf{invalidates} the record (\texttt{SWAP\_SELF}, zero tolerance);
\item global page traffic is recorded (\texttt{swap\_background\_kb}). The pre-registered procedure: regress latency on it within configuration, and set the cutoff where the effect becomes material. Result on the Orin: \textbf{1.66 ms per MB, 95\% CI [0.30, 2.57]} (config fixed effects, bootstrap over 28 configurations; 1.29 [0.05, 2.69] without the three runs above 2 MB). The effect reaches the measurements' noise at 1--2 MB; the cutoff is \textbf{2 MB}. A run above it is labelled \texttt{SWAP\_BACKGROUND}: its \emph{timing} carries up to $\sim$15 ms of contamination on a $\sim$7 s run. \textbf{This is a timing-quality label, not a feasibility outcome:} the run completed. A 0.5 MB cutoff (the between-run noise reference) would label 17 runs instead of 3.
\item The swap rule was revised during the study (Sec. A.11).
\end{itemize}
\end{itemize}
\subsection{Failures are results}
Every configuration produces a record. \texttt{OOM} records carry the live stage and both allocated and reserved peaks; runtime errors carry a traceback. A memory-clean assertion after any failure (allocated within 5\% of baseline) aborts the sweep, because a leak would corrupt every later configuration. On the Orin an out-of-memory failure surfaces as a PyTorch internal assertion (\texttt{NVML\_SUCCESS == r}): PyTorch's out-of-memory branch queries NVML, which Jetson lacks. The harness classifies it as \texttt{OOM}; anyone reproducing these rows will see that message.

\subsection{Provenance in every record}
\begin{itemize}[leftmargin=*,itemsep=1pt,topsep=2pt]
\item \emph{Code and environment:} the repository SHA and dirty flag, the SHA of every vendored reference repository, the lockfile hash, and the NumPy, driver and torch versions.
\item \emph{Device state:} device id, class and specification; power mode; clocks pinned and the actual MHz; temperature and clock at start and end; host timezone (timestamps are UTC).
\item \emph{Inputs:} the NF4 checkpoint hash and the image-processor backend.
\item \emph{Attention backend:} requested and resolved. The resolved value comes from walking the module tree after load, not from the constructor argument.
\item \emph{Guards:} everything the guards observed.
\end{itemize}
A result without provenance is not written.

\subsection{Cross-device equivalence}
Before any Orin measurement, the same POPE questions run on the 3060 and the Orin:

\begin{enumerate}[leftmargin=*,itemsep=1pt,topsep=2pt]
\item \textbf{Encoder only, unpruned.} Vision tower and projector from the same verified checkpoint; bit-identical to the full model's features.
\item \textbf{The smallest runnable configuration} (ToMe@64), compared on generated tokens.
\end{enumerate}
Result:

\begin{itemize}[leftmargin=*,itemsep=1pt,topsep=2pt]
\item preprocessed pixels bit-identical, 9/9;
\item generated tokens identical, 9/9;
\item encoder features within relative L2 0.7--1.8\%.
\end{itemize}
The feature divergence begins at the patch-embedding convolution, before any attention, and its size on the probed image (1.2\%; 0.7--1.8\% over the nine) is below the within-device effect of switching attention kernels (1.5--2.8\%); the two ranges overlap at the top.

\subsection{Disclosed revisions of pre-registered thresholds}
Two thresholds were revised after seeing data, and two readings were made after seeing data. All four are disclosed here.

\begin{enumerate}[leftmargin=*,itemsep=1pt,topsep=2pt]
\item \textbf{Cross-device feature tolerance.} It was calibrated on two sm\_86 GPUs with the same torch build (relative L2 $\le$ 5e-3), and it does not transfer to sm\_86 vs sm\_87 with different cuDNN. It was replaced by four criteria, all met: pixel identity, divergence onset before attention, typical magnitude below the attention-backend baseline (the ranges overlap at the top: 0.7--1.8 \% against 1.5--2.8 \%), and token equivalence.
\item \textbf{Swap rule.} ``Any global page movement on unified memory invalidates the run'' could not distinguish pressure on our process from ambient zram housekeeping (0.8 MB in a 5.7 s run, our VmSwap 0.0). It was split into \texttt{SWAP\_SELF} plus recorded background traffic, and retro-applied without re-running anything.
\item \textbf{SparseVLM's reference version.} The audit first compared SparseVLM with its first preprint. After our first analysis we compared it with the ICML version, the one we cite. Against the ICML table, an early accuracy check that had failed would have passed.
\item \textbf{SparseVLM port fidelity.} A rule fixed before the check said a port ``diverging'' from the release would be repaired, without defining a tolerance. After seeing the token dumps, the difference (1--2 boundary tokens of 303, identical counts and answers) was read as numerical, not a logic deviation. That is a post-hoc reading, with that evidence as its basis.
\end{enumerate}
Every other threshold was either calibrated before use or deferred to analysis.

\FloatBarrier
\section{Accuracy on GQA, MMBench, MME and TextVQA}\label{sec:supp-acc}
\subsection{Accuracy evaluation}
One implementation evaluates every benchmark: the same model loading, reducer hooks, \texttt{expand2square} preprocessing and greedy decoding as the POPE runs, with LLaVA-1.5's published prompt and scorer per benchmark. Data are pinned by dataset revision. Two POPE checks are the exceptions the main text names: SparseVLM's comparison with its ICML table runs in SparseVLM's own pipeline, and OC-VTP's uses pooled F1 (Sec. C).

\begin{center}\footnotesize
\begin{tabularx}{\linewidth}{@{}>{\raggedright\arraybackslash}X>{\raggedright\arraybackslash}X>{\raggedright\arraybackslash}X>{\raggedright\arraybackslash}X@{}}
\toprule
benchmark & questions & template & metric \\
\midrule
POPE & full release, 9,000 & llava-hf & F1 (mean over the three categories) \\
GQA & committed seeded subset, 2,000 & llava-hf & exact match \\
MMBench en-dev & full, 4,329 (16,669 with every option rotation) & llava-hf & circular accuracy (round 0 also recorded) \\
MME & full, 2,374 & \texttt{vicuna\_v1} & perception + cognition total \\
TextVQA & full val, 5,000 & \texttt{vicuna\_v1}, LLaVA's own OCR-token file & VQA soft accuracy \\
\bottomrule
\end{tabularx}
\end{center}
\begin{itemize}[leftmargin=*,itemsep=1pt,topsep=2pt]
\item \emph{Validation before any method ran:} unpruned LLaVA-1.5-7B at fp16 must land within a registered tolerance of its published vanilla row (MME $\pm$ 30, MMBench $\pm$ 1.0, GQA and TextVQA $\pm$ 2.0).
\item \emph{Disclosed:} the first validation used the llava-hf template on all four benchmarks. GQA (61.35 vs 61.9) and MMBench (63.99 vs 64.7) passed; MME (1799.28 vs 1862) and TextVQA (55.97 vs 58.2, on a 2,000-question subset) failed. A diagnostic registered before it ran moved those two to LLaVA's own evaluation protocol. Its rule: a benchmark adopts that protocol for all its rows only if it brings unpruned within the unchanged tolerance. Both did: MME 1878.72; TextVQA 58.31 on the full validation set. The cause is the conversation template (MME perception +51.23; TextVQA +1.43). The TextVQA subset's draw accounts for another 0.91. LLaVA's OCR file gives byte-identical prompts. GQA and MMBench keep llava-hf, under which they passed.
\item \emph{Regimes:} fp16 on the 3090 is primary (comparable to the published tables); NF4 is secondary. Each benchmark's method rows share one device with its own unpruned row. Qwen2.5-VL is evaluated on POPE only.
\item \emph{Labelled variants inherit:} \texttt{visionzip\_memopt} gives byte-identical answers and token ids to \texttt{visionzip} on 50 items of every benchmark in both regimes. \texttt{zoo\_prune\_memopt}'s selection is bit-identical to the release's.
\end{itemize}

\begin{table}[h]\centering\small
\fitwidth{\begin{tabular}{@{}lcccc@{}}
\toprule
 & \multicolumn{2}{c}{fp16} & \multicolumn{2}{c}{NF4} \\
\cmidrule(lr){2-3}\cmidrule(l){4-5}
 & native$^\ast$ & adaptation & native$^\ast$ & adaptation \\
\midrule
GQA & 14/14 & 0/6 & 14/14 & 0/6 \\
MMBench & 11/14 & 0/6 & 2/14 & 0/6 \\
MME (relative) & 9/14 & 0/6 & 4/14 & 0/6 \\
TextVQA & 14/14 & 0/6 & 14/14 & 0/6 \\
\bottomrule
\end{tabular}
}
\caption{Published vs our accuracy drops on the further benchmarks (descriptive). Rows within 2.0 of the published
drop. $^\ast$Native rows that reproduce on POPE and have a published value. MME uses relative drops.}
\label{tab:supp-ddelta}
\end{table}
\begin{table}[h]\centering\small
\fitwidth{\begin{tabular}{@{}lcccccc@{}}
\toprule
 & \multicolumn{3}{c}{fp16} & \multicolumn{3}{c}{NF4} \\
\cmidrule(lr){2-4}\cmidrule(l){5-7}
tokens & 192 & 128 & 64 & 192 & 128 & 64 \\
\midrule
unpruned & \multicolumn{3}{c}{61.35} & \multicolumn{3}{c}{60.85} \\
random & 60.00 & 58.90 & 56.70 & 58.95 & 57.40 & 56.55 \\
ToMe & 58.50 & 58.20 & 56.90 & 57.60 & 57.65 & 55.65 \\
VisionZip & 58.65 & 57.00 & 55.65 & 58.65 & 56.85 & 55.50 \\
DivPrune & 59.90 & 59.05 & 57.15 & 60.15 & 59.35 & 57.40 \\
FastV & 58.20 & 56.00 & 52.75 & 57.75 & 55.30 & 51.65 \\
ZOO-Prune & 59.80 & 59.15 & 57.85 & 59.90 & 59.50 & 57.30 \\
OC-VTP & 58.90 & 57.35 & 54.35 & 59.45 & 58.05 & 54.45 \\
SparseVLM & 59.05 & 58.40 & 52.45 & 58.60 & 58.30 & 52.55 \\
\bottomrule
\end{tabular}
}
\caption{GQA accuracy (committed 2,000-question subset; llava-hf template), RTX 3090.}
\end{table}
\begin{table}[h]\centering\small
\fitwidth{\begin{tabular}{@{}lcccccc@{}}
\toprule
 & \multicolumn{3}{c}{fp16} & \multicolumn{3}{c}{NF4} \\
\cmidrule(lr){2-4}\cmidrule(l){5-7}
tokens & 192 & 128 & 64 & 192 & 128 & 64 \\
\midrule
unpruned & \multicolumn{3}{c}{63.99} & \multicolumn{3}{c}{62.76} \\
random & 60.89 & 59.00 & 55.32 & 60.50 & 58.84 & 55.56 \\
ToMe & 61.93 & 60.73 & 58.24 & 61.88 & 61.28 & 58.37 \\
VisionZip & 64.38 & 62.90 & 60.01 & 63.73 & 62.51 & 60.59 \\
DivPrune & 63.48 & 63.02 & 61.05 & 62.95 & 62.76 & 60.96 \\
FastV & 63.85 & 63.02 & 59.04 & 62.49 & 61.65 & 58.17 \\
ZOO-Prune & 63.09 & 62.81 & 60.80 & 63.22 & 62.49 & 60.96 \\
OC-VTP & 64.31 & 63.69 & 59.07 & 63.80 & 62.81 & 58.91 \\
SparseVLM & 64.38 & 64.73 & 61.15 & 64.08 & 63.76 & 60.38 \\
\bottomrule
\end{tabular}
}
\caption{MMBench en-dev, circular accuracy (llava-hf template), RTX 3090.}
\end{table}
\begin{table}[h]\centering\small
\fitwidth{\begin{tabular}{@{}lcccccc@{}}
\toprule
 & \multicolumn{3}{c}{fp16} & \multicolumn{3}{c}{NF4} \\
\cmidrule(lr){2-4}\cmidrule(l){5-7}
tokens & 192 & 128 & 64 & 192 & 128 & 64 \\
\midrule
unpruned & \multicolumn{3}{c}{1878.7} & \multicolumn{3}{c}{1825.7} \\
random & 1723.3 & 1660.2 & 1577.2 & 1772.9 & 1689.6 & 1546.9 \\
ToMe & 1722.1 & 1679.1 & 1591.6 & 1765.1 & 1702.0 & 1653.5 \\
VisionZip & 1777.2 & 1744.0 & 1698.8 & 1842.6 & 1789.6 & 1678.4 \\
DivPrune & 1736.8 & 1708.0 & 1606.9 & 1790.4 & 1748.2 & 1659.6 \\
FastV & 1843.2 & 1755.8 & 1572.8 & 1824.5 & 1788.9 & 1599.5 \\
ZOO-Prune & 1779.8 & 1718.0 & 1628.6 & 1806.7 & 1756.8 & 1674.9 \\
OC-VTP & 1789.1 & 1760.4 & 1646.6 & 1842.8 & 1779.4 & 1667.1 \\
SparseVLM & 1761.1 & 1742.5 & 1571.5 & 1811.7 & 1766.1 & 1553.2 \\
\bottomrule
\end{tabular}
}
\caption{MME total, perception plus cognition (LLaVA's conversation template), RTX 3090.}
\end{table}
\begin{table}[h]\centering\small
\fitwidth{\begin{tabular}{@{}lcccccc@{}}
\toprule
 & \multicolumn{3}{c}{fp16} & \multicolumn{3}{c}{NF4} \\
\cmidrule(lr){2-4}\cmidrule(l){5-7}
tokens & 192 & 128 & 64 & 192 & 128 & 64 \\
\midrule
unpruned & \multicolumn{3}{c}{58.31} & \multicolumn{3}{c}{57.52} \\
random & 53.19 & 51.32 & 48.67 & 52.47 & 50.70 & 47.77 \\
ToMe & 54.79 & 53.68 & 51.94 & 54.13 & 53.07 & 51.26 \\
VisionZip & 57.36 & 56.73 & 55.50 & 56.94 & 56.27 & 55.32 \\
DivPrune & 56.89 & 55.72 & 54.62 & 55.98 & 55.28 & 54.68 \\
FastV & 58.13 & 57.06 & 55.25 & 57.40 & 56.88 & 55.16 \\
ZOO-Prune & 57.07 & 57.20 & 55.41 & 56.64 & 56.68 & 55.23 \\
OC-VTP & 57.19 & 56.32 & 54.36 & 56.78 & 55.72 & 53.80 \\
SparseVLM & 57.67 & 56.77 & 53.25 & 57.31 & 55.86 & 52.96 \\
\bottomrule
\end{tabular}
}
\caption{TextVQA accuracy, full validation set (LLaVA's template and OCR tokens), RTX 3090.}
\end{table}

\FloatBarrier
\section{Provenance audit in full}\label{sec:supp-provenance}
\subsection{What we audited}
Every comparison row in the LLaVA-1.5-7B tables of three papers, POPE column: SparseVLM v1 Table 1, VisionZip v1 Table 1 and ZOO-Prune v4 Table 1 (48 rows), plus OC-VTP's own rows (its v2 table) and SparseVLM's own rows in its ICML version. The reproduction counts below use the 21 rows of our seven methods (15 native, 6 adaptation), one per method and budget.

\begin{itemize}[leftmargin=*,itemsep=1pt,topsep=2pt]
\item \emph{Labels:} each row is labelled \texttt{measured\_by} (its paper ran it) or \texttt{inherited\_from} (an earlier table's row).
\item \emph{Inheritance:} established \textbf{only by cell-matching}. Every shared column must equal an earlier table's row for the same method and budget, with tables ordered by arXiv identifier. The precision tell (two decimals vs one decimal zero-padded) only flags candidates. It never establishes a label.
\item \emph{Sources:} pinned by arXiv identifier \textbf{with version} and access date. A local copy of every document is archived with its hash as a secondary record (Source archive, at the end of this section).
\end{itemize}
\subsection{Reproduction table}
Our measurement is the canonical fp16 pipeline on the full POPE release (9,000 questions, mean per-category F1; unpruned 86.02 against the published 85.9), with two exceptions, as in the main text: SparseVLM's rows run in its own pipeline against its own unpruned 85.92, and OC-VTP's use pooled F1 against the unpruned run of their own session, 85.65. Each row's published accuracy \emph{drop} is compared with ours, each against its own unpruned row. The verdict rule was fixed before the table was built: a row reproduces if the drops differ by at most 2 points.

\emph{How much the unpruned baseline itself moves.} Two fp16 full-POPE runs of the unpruned model on the same RTX 3090 (29 Oct and 1 Nov) differ on 64 of the 9,000 answers: pooled F1 86.00 against 85.65 (mean per-category F1 86.02 against 85.66). The configurations the first run measured after a harness update on 29 Oct (VisionZip, FastV, ZOO-Prune) are answer-identical in the two runs; the ten it measured before that update (unpruned, random, ToMe, DivPrune) differ by 64--502 answers. We did not isolate which change in that update moved them. The DivPrune, VisionZip and ZOO-Prune rows below use the first run (86.02), OC-VTP's the second (its only session, pooled F1 85.65), and SparseVLM's its own pipeline (85.92). Scoring the nine DivPrune, VisionZip and ZOO-Prune rows against the second run instead changes no verdict: all nine stay within 2 points (largest difference 1.82), and 7 of the 9 rather than 8 are within 1 point (11 of 15 native rows instead of 12).

\textbf{Counts first} (each row is one method $\times$ budget, measured against the paper version named in the row; for SparseVLM that is its ICML version, to which the reference moved after the audit had first pinned the preprint):

\begin{center}\footnotesize
\begin{tabularx}{\linewidth}{@{}>{\raggedright\arraybackslash}X>{\raggedright\arraybackslash}X>{\raggedright\arraybackslash}X>{\raggedright\arraybackslash}X>{\raggedright\arraybackslash}X@{}}
\toprule
interface to a token budget & methods (release, pipeline) & rows & reproduce & difference of drops \\
\midrule
\textbf{native}: the released code takes a token count or ratio & DivPrune, VisionZip, ZOO-Prune (our canonical pipeline) & 9 & \textbf{9 / 9} & 0.02 -- 1.47 \\
native & OC-VTP (\texttt{1755633bd67d}, canonical pipeline scored with pooled F1; 5-seed means, v2) & 3 & \textbf{2 / 3} & 0.20 / 1.54 / \textbf{3.10} at 192 / 128 / 64 \\
native & SparseVLM, the release we benchmark (\texttt{a9e71427}, its own pipeline) against its ICML version & 3 & \textbf{3 / 3} & 0.06 / 0.02 / 0.09 \\
\textbf{native, total} & 5 methods & \textbf{15} & \textbf{14 / 15} &  \\
\textbf{adaptation}: a citing paper must choose a mapping & ToMe, FastV & 6 & \textbf{0 / 6} & ToMe 14.7 -- 32.2; FastV 12.1 -- 13.0 \\
\bottomrule
\end{tabularx}
\end{center}
\begin{itemize}[leftmargin=*,itemsep=1pt,topsep=2pt]
\item \emph{SparseVLM has two paper versions and two code eras.} The release we benchmark (\texttt{a9e71427}) reproduces the ICML version, the one we cite (0.06 / 0.02 / 0.09; our port in the canonical pipeline 0.36 / 0.88 / 0.87), and misses the first preprint (1.76 / \textbf{4.48} / \textbf{2.49}). The earlier release A (\texttt{b72c5d6}) reproduces the preprint (0.16 / 0.11 / 0.69) and misses the ICML table (1.86 / \textbf{4.61} / \textbf{3.09}). The audit first pinned the preprint; the reference moved to the ICML version after our first analysis (disclosed as a revision after seeing data). The preprint's numbers are the ones other papers reprint, so the carry-forward analysis keeps them for those rows.
\item \emph{The one native exception, OC-VTP@64, described after the count:}
\begin{itemize}[leftmargin=*,itemsep=1pt,topsep=2pt]
\item Per POPE image, OC-VTP's own release selects 17.5 distinct slot tokens (median, 50 images), where the paper reports 50.7 as an average over its benchmarks. The released code then tops the count back up to the budget, so the LLM receives 64 tokens either way. Our port matches the release (18.0; answers 49 / 50).
\item OC-VTP's table does not state whether its POPE column is F1 or accuracy. Under accuracy all three budgets would pass; under F1, the metric we registered, 64 fails.
\item On GQA, MMBench, MME and TextVQA its 64-token drop is within 2.0 of the published one.
\item \emph{Baselines and metric, saved:} OC-VTP's rows are measured against the unpruned run of their own session (pooled F1 85.65, accuracy 86.73), not the canonical 86.02. Against 86.02 the gaps would be 0.58 / 1.91 / 3.47 instead of 0.20 / 1.54 / 3.10: the same verdicts. If the published column is accuracy, the gaps are 0.03 / 0.73 / 0.59.
\item None of this explains the failure away. \textbf{OC-VTP@64 is a failure and is reported as one}, flagged in the accuracy table.
\end{itemize}
\end{itemize}
\textbf{Inheritance propagates both verdicts unchanged.} FastV's three rows appear identically in SparseVLM v1, VisionZip v1 and ZOO-Prune v4. ZOO-Prune's unpruned and ToMe rows are SparseVLM v1's, cell for cell: 28 of 28 cells across seven benchmarks at 576 / 192 / 128 / 64. ZOO-Prune's Avg. column equals the seven-benchmark mean of those same cells. OC-VTP's CVPR 2026 table labels its SparseVLM rows ``ICML'25'' but prints the first preprint's numbers (POPE 83.6 / 80.5 / 75.1; the ICML table has 85.3 / 85.0 / 77.5), and its FastV rows are the same 64.8 / 59.6 / 48.0.

\textbf{A second source for ToMe.} LLaVA-PruMerge's Table 7 (arXiv v6) reports LLaVA-1.5 + ToMe at 25\% of the visual tokens with POPE 51.0 against its vanilla 85.9, and does not say where ToMe was applied. That is 144 tokens, not one of our budgets; our ToMe at 128 tokens, fewer, keeps POPE above unpruned. ToMe's own authors report no VLM row, so every ToMe-on-LLaVA number, including ours, is someone's adaptation.

\textbf{FastV's configuration.} SparseVLM's printed FLOPs for its FastV rows are consistent with K = 1, not the fork's K = 2 (an inference from fitting its cost accounting, not a measurement). Under K = 1 our FastV lands 8.0 / 6.0 / 36.4 points from the cited drops: the one configuration that table implies does not reproduce either.

\textbf{SparseVLM's own description, tested.} SparseVLM v1 describes its ToMe baseline as merging ``both modalities'' in its pruned LLM layers. Inside SparseVLM's code, environment and scorer (8,910 questions): merging visual tokens only gives 85.95 / 84.36 / 76.16; merging the question's tokens as well gives 71.70 / 66.14 / 58.38 at SparseVLM's own pruning settings (published 72.4 / 62.8 / 52.5; drops within 0.72 / 3.32 / 5.86) and 77.31 / 72.01 / 66.46 when the visual-token average is matched to the budget. At SparseVLM's own settings the merged-away text tokens use up each layer's removals, so the visual-token average is 104.35 / 74.46 / 49.18, not the label; when merges consume SparseVLM's text raters, every text token rates instead (4,525 / 8,126 / 20,541 layer events over 8,910 questions). The second reading is the closest we found, and it reproduces one of three cells.

\textbf{DivPrune's rows are not a fully independent check.} They come from ZOO-Prune's Table 1, and ZOO-Prune's code is built on DivPrune's repository. DivPrune's own paper reports no row at 192 / 128 / 64 on LLaVA-1.5-7B (its LLaVA-1.5 operating point is a 0.098 ratio, 56 tokens), and it scores TextVQA without OCR tokens and MME by perception only; none of its own numbers enter our tables. Its published POPE drops are within about one point of zero, so the drop rule cannot fail it on POPE, while it would reject the random control at every budget (random's drops 2.07 / 4.67 / 9.71).

\textbf{``Five seeds'' differ.} Our OC-VTP seeds change only the slots' random initialisation at inference (spread $\pm$0.03 to $\pm$0.17 F1); OC-VTP's printed spreads ($\pm$0.6 to $\pm$2.2) are 10--20$\times$ wider and their source is not stated. We compare the means; the spreads are not equivalent.

\textbf{Independent check of the source row.} ToMe was run inside SparseVLM's own code, model, loader, prompt, preprocessing and scorer, on the full POPE set, in SparseVLM's pinned environment. That pipeline reproduces every row of the source table it can reproduce:

\begin{itemize}[leftmargin=*,itemsep=1pt,topsep=2pt]
\item vanilla: 85.92 vs 85.9;
\item SparseVLM (release A, against the preprint's table): 83.46 / 80.41 / 74.43 vs 83.6 / 80.5 / 75.1.
\end{itemize}
It does not reproduce the ToMe row: 85.95 / 84.36 / 76.16 vs 72.4 / 62.8 / 52.5, at budgets matched in SparseVLM's own accounting.

\subsection{Mechanism: the citing paper had to decide something the original left open}
Both failing methods required a choice that the citing paper did not state.

\begin{itemize}[leftmargin=*,itemsep=1pt,topsep=2pt]
\item \textbf{Setting transfer (ToMe).} An image-classification ViT method placed inside a VLM. Where the merge happens (which tower, which layers, which r schedule) is not specified. The SparseVLM repository owner describes merging ``in our pruned LLM layers'' (SparseVLMs issue \#36, a dated public comment, archived). Ours merges in the CLIP tower, with a schedule that lands exactly on the budget.
\item \textbf{Parameter transfer (FastV).} FastV is controlled by (K, R). Mapping that onto ``N tokens'' is a choice the citing paper does not state.
\begin{itemize}[leftmargin=*,itemsep=1pt,topsep=2pt]
\item \emph{Our mapping:} FastV's own repository default. K = 2; kept image tokens = budget.
\item \emph{Verified from the KV cache after a real prefill:} 576 visual tokens at layers 0--1, then exactly the budget at layers 2--31.
\item \emph{Ours vs the cited row:} 77.91 / 72.70 / 60.21 against 64.8 / 59.6 / 48.0.
\item \emph{SparseVLM's own FastV configuration} is not in its repository, so its mapping cannot be recovered.
\end{itemize}
\end{itemize}
Our ToMe is itself an adaptation. That is the point: the published rows do not specify one, whereas ours is documented here and checked against the source pipeline.

\textbf{Statistics.} The counts come from \textbf{seven methods}, and budgets within a method are not independent.

\begin{itemize}[leftmargin=*,itemsep=1pt,topsep=2pt]
\item \emph{At the method level} (``reproduces at every budget''): native 4 / 5 vs adaptation 0 / 2, Fisher's exact p = 0.14. Against SparseVLM's first preprint instead of its ICML version: 3 / 5 vs 0 / 2, p = 0.43.
\item \emph{At the row level:} 14 / 15 vs 0 / 6 (p = 1.3 $\times$ 10$^-$$^4$). That treats non-independent rows as independent, so it is not a valid test, and it is given only so a reader need not compute it.
\item \textbf{We make no significance claim.} The strength of the finding is mechanistic: it says \emph{which} rows to re-measure rather than inherit.
\end{itemize}
\textbf{Registered predictions} (registered 2026-10-30T07:35:37Z, before any further measurement):

\begin{center}\footnotesize
\begin{tabularx}{\linewidth}{@{}>{\raggedright\arraybackslash}X>{\raggedright\arraybackslash}X>{\raggedright\arraybackslash}X>{\raggedright\arraybackslash}X@{}}
\toprule
method & interface & unstated choice? & prediction \\
\midrule
SparseVLM & native & no & reproduces --- already measured before registration (release A against the first preprint: reproduces). As registered, against the first preprint's Table 1, the release we pin misses at 128 and 64 (differences of drops 1.76 / 4.48 / 2.49) and our port at 128 (1.34 / 3.62 / 1.53); against the ICML version we cite, both reproduce (Disclosed revisions of pre-registered thresholds, item 3) \\
PyramidDrop & per-stage layers and ratio $\lambda$; ``N'' is an average over layers & yes & at risk \\
HiRED & takes a budget, distributes it over partitions & no & reproduces \\
LLaVA-PruMerge (excluded, main Sec. 2) & adaptive count; fixed N needs a forced cap & yes & at risk \\
\bottomrule
\end{tabularx}
\end{center}
Among the rows we measured, the only native row that fails is OC-VTP@64 (difference of drops 3.10, described above; its POPE metric is unstated); the passing native row nearest the 2.0 line is OC-VTP@128 (1.54).

\subsection{Same method name, same budget label, two releases}
The cleanest single instance of a published number being a claim about one implementation. Both releases below are public commits of the same repository, \texttt{Gumpest/\allowbreak{}SparseVLMs}; nothing here judges how or why the code changed.

\begin{center}\footnotesize
\begin{tabularx}{\linewidth}{@{}>{\raggedright\arraybackslash}X>{\raggedright\arraybackslash}X>{\raggedright\arraybackslash}X@{}}
\toprule
 & release A, \texttt{b72c5d6} & release B, \texttt{a9e71427} \\
\midrule
commit date & 2024-10-22 (the last commit labelled SparseVLM v1) & 2026-07-30 (repository HEAD at our clone, 2026-09-20; the version this study pins) \\
relation to the paper & in its pinned environment it reproduces the first preprint's SparseVLM POPE rows: 83.46 / 80.41 / 74.43 vs 83.6 / 80.5 / 75.1 at 192 / 128 / 64. A rebuilt copy reproduces 201 / 201 per-question answers & its default path (\texttt{USE\_VERSION} unset; the authors' ``v1.5'' logic) reproduces the ICML table: 85.38 / 85.00 / 77.61 vs 85.3 / 85.0 / 77.5 \\
method name, budget labels & SparseVLM; 192 / 128 / 64 & SparseVLM; 192 / 128 / 64 \\
relevance ranking & text-rater attention over visual tokens & the same: on 50 identical inputs at 128, A's kept set after layer 2 is a strict subset of B's on every question \\
tokens kept & $\lfloor$rank $\times$ scale + bias$\rfloor$ at LLM layers 2 / 6 / 15 / 19 (data-dependent) & a fixed table at layers 2 / 6 / 15: 303 / 110 / 36 at 128 \\
budget by its own accounting (192 / 128 / 64; median [range] over 1,500 questions for A) & 192.19 [130.6--253.8] / 128.69 [95.1--162.3] / 63.31 [53.0--73.6] (an earlier check's realised values 192.18 / 128.57 / 63.26) & 192.03 / 128.62 / 64.81 \\
visual tokens entering each layer (medians; layers 0--2 / 3--6 / 7--15 / 16--31; each pruning layer runs on its full input, while SparseVLM's own accounting counts it at its pruned size, i.e. groups 0--1 / 2--5 / 6--14 / 15--31, which gives its 192.03) & 192: 576 / 177 / 165 / 165; 128: 576 / 111 / 97 / 97; 64: 576 / 43 / 27 / 27 & 192: 576 / 309 / 204 / 113; 128: 576 / 312 / 117 / 39; 64: 576 / 82 / 32 / 18 \\
POPE F1 at ``128'' & 80.41 (A's own pipeline; preprint 80.5) & \textbf{85.00} (B's own pipeline, full POPE; ICML 85.0); 84.22 (our port of B, fp16, canonical pipeline) \\
\bottomrule
\end{tabularx}
\end{center}
Same name, same budget label, the same relevance ranking, and a different token-count rule. At ``128'' the two releases reach the same layer-averaged budget by their own accounting, but distribute it differently, and they differ by 4.6 F1 in their own pipelines (B 85.00 vs A 80.41; 192: 85.38 vs 83.46; 64: 77.61 vs 74.43). The first preprint's numbers belong to A; the ICML version's belong to B, the release we pin. A table that cites ``SparseVLM@128'' without a paper version and a commit names neither.

\emph{Which version the baseline rows come from.} The FastV and ToMe rows we audit are those of SparseVLM's first preprint, the version VisionZip and ZOO-Prune reprint. Its ICML version keeps the ToMe rows (on the benchmarks both print) but prints larger FastV drops at 128 and 64 tokens (POPE 53.4 and 38.2 against 85.9, drops of 32.5 and 47.7, where the preprint has 26.3 and 37.9); against them FastV fails by more. SparseVLM's own rows are compared with the ICML version we cite.

\emph{Accounting:} every method in our tables other than SparseVLM holds exactly its budget from layer 0. SparseVLM's rows are labelled with their release's accounting.

\subsection{The carry-forward signature in printed percentages}
The tables print relative values: percentages of their own unpruned row, or an Avg. over them. Recomputing those percentages from each table's own cells identifies rows carried forward from an earlier version.

\begin{itemize}[leftmargin=*,itemsep=1pt,topsep=2pt]
\item \textbf{SparseVLM v1 $\to$ v4.} v1 has 80 cells with \textbf{0 inconsistent}. In v4, every ToMe absolute value and every printed percentage is unchanged from v1. v4's ToMe percentages match \textbf{v1's} upper-bound row (MMB 64.7, MME 1862, VQAText 58.2), not v4's revised one (64.6, 1864, 58.3). The rows were carried into v4 unchanged.
\item \textbf{FastV, by contrast, was partly revised:} POPE@128 59.6 $\to$ 53.4, POPE@64 48.0 $\to$ 38.2. So the observation is narrower than ``inherited rows are never revised''. Each version's FastV@64 value is internally consistent; we use v1's, which later tables inherited.
\item \textbf{VisionZip v1} has 143 cells: 4 inconsistent, 1 within rounding, and every POPE cell consistent. The inconsistencies (MMVet, LLaVA-Bench, ScienceQA) lie outside the columns we use. One Avg. (FastV@128: printed 83.5\%, its own cells average 84.4\%) is recorded as an observation with no claim attached.
\item \textbf{ZOO-Prune v4} prints only an Avg. column; all 25 values equal the recomputed means.
\end{itemize}
\begin{center}\footnotesize
\begin{tabularx}{\linewidth}{@{}>{\raggedright\arraybackslash}X>{\raggedright\arraybackslash}X>{\raggedright\arraybackslash}X>{\raggedright\arraybackslash}X>{\raggedright\arraybackslash}X>{\raggedright\arraybackslash}X@{}}
\toprule
table (audited version) & percentage cells recomputed & inconsistent & within rounding & Avg. rows recomputed & Avg. inconsistent \\
\midrule
SparseVLM v1, Table 1 & 80 & 0 & 2 & --- & --- \\
SparseVLM v4, Table 1 & 104 & 3 & 6 & --- & --- \\
VisionZip v1, Table 1 & 143 & 4 & 1 & 13 & 1 \\
ZOO-Prune v4, Table 1 & --- (prints only Avg.) & --- & --- & 25 & 0 \\
\bottomrule
\end{tabularx}
\end{center}
SparseVLM v4's 9 flagged cells are 7 ToMe cells, whose percentages were computed against v1's upper-bound row and carried into v4 unchanged (above), and 2 PDrop cells.

\subsection{Source archive: why version identifiers, not hashes}
The same arXiv HTML URL (\texttt{2509.24837v4}) returned \textbf{two different renderings} on one day: sha256 \texttt{1f00061b\dots{}} at 19:46 and \texttt{29f73906\dots{}} (the audited one) at 21:43. Table 1's content was identical in both. A file hash therefore cannot be the identity of an HTML source.

\begin{itemize}[leftmargin=*,itemsep=1pt,topsep=2pt]
\item \emph{How sources are pinned:} by version identifier and access date, with the hash kept as a secondary record.
\item \emph{The archive:} every document the audit depends on is held locally (six documents, all audited hashes matching), so a future re-render cannot invalidate the audit.
\end{itemize}

\begin{table}[h]
\centering\small\setlength{\tabcolsep}{3.5pt}
\fitwidth{\begin{tabular}{@{}lcccccc@{}}
\toprule
 & \multicolumn{2}{c}{POPE} & \multicolumn{4}{c}{within 2.0, further benchmarks$^\ddagger$} \\
\cmidrule(lr){2-3}\cmidrule(l){4-7}
interface & reproduce & $|\Delta-\Delta|$ & GQA & MMB & MME$^\ast$ & TextVQA \\
\midrule
native & 14/15 & 0.02--3.10 & 14/14 & 11/14 & 9/14 & 14/14 \\
adaptation & 0/6 & 12.09--32.24 & 0/6 & 0/6 & 0/6 & 0/6 \\
\bottomrule
\end{tabular}
}
\caption{Do published drops reproduce? POPE: rows whose drop is within 2.0 F1 of ours, and the range of
$|\Delta_\mathrm{ours}-\Delta_\mathrm{published}|$. $^\ddagger$Further benchmarks (fp16), descriptive only: of the
native rows that reproduce on POPE and have a published value, how many stay within 2.0. $^\ast$MME: relative drops.}
\label{tab:repro}
\end{table}

\FloatBarrier
\section{Memory: the released implementation and the loader}\label{sec:supp-loader}
\subsection{Where the memory goes}
ZOO-Prune's released selection step (SADS) computes pairwise cosine similarity over the 576 projected visual features with a broadcast: \texttt{F.cosine\_similarity(v.unsqueeze(1), v.unsqueeze(0), dim=-1)}, with v of shape 576 $\times$ 4096, in fp16. torch normalises both broadcast operands and multiplies before reducing (the same computation in torch 2.1.2, the version ZOO-Prune pins, and in our 2.5.1). That materialises \texttt{[576, 576, 4096]} fp16 intermediates of \textbf{2,717,908,992 bytes (2.53 GiB) each}. On top come the released perturbation block's m = 64 projections (2 $\times$ \texttt{[64$\cdot$576, 1024]} at 72 MiB and 2 $\times$ \texttt{[64$\cdot$576, 4096]} at 288 MiB, 720 MiB together).

The selection step peaks \textbf{9,215 MiB above baseline}. That figure was measured on real features with the LLM freed so that it fits. It does not depend on the budget k.

\subsection{An equivalent evaluation order}
\texttt{zoo\_prune\_memopt} evaluates the same broadcast \textbf{16 query rows at a time} (\texttt{[16, 576, 4096]} intermediates, 72 MiB each).

\begin{itemize}[leftmargin=*,itemsep=1pt,topsep=2pt]
\item \emph{Same arithmetic:} the same kernel runs on the same elements, so the result is \textbf{bit-identical}. The cosine matrix was verified bitwise on real samples at chunks of 1, 16 and 64 rows.
\item \emph{Same selections:} 90/90 identical selections (30 POPE questions $\times$ three budgets).
\item \emph{Peak:} the selection-step peak falls \textbf{7.2$\times$} (9,215 $\to$ 1,284 MiB). The remaining 1,284 MiB is mostly the released perturbation block (720 MiB of projections, unchanged), with the chunk's intermediates and allocator overhead.
\item \emph{Not the PyTorch version, not the allocator:} the isolated cosine broadcast peaks 7,779 MiB above baseline under both torch 2.1.2 (the version ZOO-Prune pins) and 2.5.1, with identical results; the 9,215 MiB step peak adds the rest of the step. With the allocator setting ZOO-Prune's run script uses (\texttt{expandable\_segments:True}), both orders still run out of memory in selection on the Orin in all 30 attempts.
\item \emph{VisionZip, on a smaller scale:} its release keeps the attention maps of all 24 ViT layers but reads one, which puts its peak 256 MiB above the random control's; the memory-optimised VisionZip row keeps only the map it reads, selects identically, and lowers the run's peak by 244 MiB.
\end{itemize}
A normalised-matmul formulation (same mathematics, different arithmetic) was tried first and \textbf{rejected}:

\begin{itemize}[leftmargin=*,itemsep=1pt,topsep=2pt]
\item it accumulates exact products in fp32 and rounds once, where the released kernel rounds each product to fp16;
\item its entries differ by one fp16 ulp in $\sim$25\% of the matrix;
\item SADS's greedy argmax follows those ties: 30/30 identical selections at 64, 24/30 at 128, 18/30 at 192.
\end{itemize}
The memopt row therefore changes \textbf{only the evaluation order}, and the delta between the two rows is implementation-induced deployment cost.

\subsection{Consequences per device}
\begin{center}\footnotesize
\begin{tabularx}{\linewidth}{@{}>{\raggedright\arraybackslash}X>{\raggedright\arraybackslash}X>{\raggedright\arraybackslash}X@{}}
\toprule
device & released \texttt{zoo\_prune} & \texttt{zoo\_prune\_memopt} \\
\midrule
RTX 3090 24 GB (host-passthrough record) & runs; pipeline peak \textbf{13,191 MiB}; selection 97.0 / 88.7 / 80.8 ms at 192 / 128 / 64 & runs; pipeline peak \textbf{5,628 MiB}; selection 98.8 / 91.0 / 82.8 ms \\
RTX 3060 12 GB & \textbf{OOM in \texttt{reduction\_select} at every budget}: 2.53 GiB requested with 10.35 GiB allocated, against 11.63 GiB capacity & \textbf{runs}; pipeline peak 5,628 MiB; selection 219.3 / 213.8 / 213.9 ms \\
Jetson Orin Nano 8 GB & \textbf{OOM in \texttt{reduction\_select}} at every budget & \textbf{OOM in \texttt{reduction\_select}} at every budget, and in 5 / 5 repeats @64 \\
\bottomrule
\end{tabularx}
\end{center}
\begin{itemize}[leftmargin=*,itemsep=1pt,topsep=2pt]
\item \textbf{The memory-optimised order is $\sim$2\% slower in selection on the 3090} (98.8 vs 97.0 ms at 192). It fits where the released order does not (the 3060), but not on the Orin.
\item \textbf{ZOO-Prune's selection costs 327--400$\times$ random's} (0.24--0.25 ms; the memopt order 336--407$\times$), the largest selection tax in our set (selection-tax discussion, main Sec. 5).
\item \emph{Accuracy is unchanged by construction:} 3090 NF4 POPE F1 (mean per category) is 86.18 / 86.90 / 85.95 at 192 / 128 / 64.
\end{itemize}
\textbf{What this shows:} for a method whose published claim is efficiency, the deployable quantity (whether it fits) belongs to the \emph{implementation}. An equivalent implementation moves the same method across the feasibility boundary of a 12 GB consumer GPU. It does not move it across the 8 GB edge board's: on the Orin the memory-optimised order also runs out of memory at every budget, in every Track A pass and in 5 / 5 repeats at 64. Every failure, released and memory-optimised, is live in the selection stage: what remains of the transient after the reordering still does not fit beside the model on the shared 8 GB.

\subsection{The stock load path fails for a model that fits}
Once resident, LLaVA-1.5-7B at NF4 needs $\sim$4.2 GB of GPU weights. The Jetson Orin Nano 8 GB has a measured budget of 6.5 GB with the desktop disabled. The stock Hugging Face + bitsandbytes load path nevertheless \textbf{fails}:

\begin{itemize}[leftmargin=*,itemsep=1pt,topsep=2pt]
\item \texttt{Params4bit.from\_prequantized} moves each tensor to the device, and NvMap (the Jetson GPU allocator) returns ENOMEM;
\item the run used the pre-quantised checkpoint, gdm3 off, and the page cache dropped immediately before the load.
\end{itemize}
\textbf{Mechanism, measured first-hand} (\texttt{/\allowbreak{}proc/\allowbreak{}meminfo} at 100 ms, the same checkpoint bytes):

\begin{center}\footnotesize
\begin{tabularx}{\linewidth}{@{}>{\raggedright\arraybackslash}X>{\raggedright\arraybackslash}X>{\raggedright\arraybackslash}X@{}}
\toprule
 & stock reader (one 4.5 GB file, mmap) & streaming reader (11 shards: copy, close, \texttt{posix\_fadvise(DONTNEED)}) \\
\midrule
free memory right after the cache drop & 6,593 MB & 6,594 MB \\
page cache during the load & \textbf{climbs 295 $\to$ 3,515 MB at failure} (peak 3,629) & \textbf{bounded 277--821 MB} \\
outcome & \textbf{fails at 86 s}: NvMap ENOMEM $\times$4; MemFree 204 MB while MemAvailable is \textbf{3,522 MB} & \textbf{loads} in 136.5 s; weights 4,208 MB \\
\bottomrule
\end{tabularx}
\end{center}
The stock reader fails with \textbf{3.5 GB nominally available}. Almost all of it is the checkpoint's own page cache, built up as the mmapped file is read, while the GPU allocator needs \emph{physically free} pages and does not force reclaim. File I/O and GPU allocation draw on one physical pool. On a discrete GPU the two never meet.

\begin{itemize}[leftmargin=*,itemsep=1pt,topsep=2pt]
\item \emph{Same bytes, same model:} the streaming reader hands transformers the same tensors. It is verified element-wise against the stock load on the 3060: 224 4-bit modules with their full quant state, and identical greedy tokens.
\item \emph{Same reader everywhere:} it is the single NF4 load path on every device.
\item \emph{Same file:} the sharded form is derived deterministically from the verified single file and pinned by its own manifest.
\item \emph{The trace} (the page-cache figure below; \texttt{/\allowbreak{}proc/\allowbreak{}meminfo} every 100 ms): after the loader's \texttt{drop\_caches}, the stock reader's page cache climbs 295 $\to$ 3,515 MB while MemFree falls to 204 MB, and the load fails. The streaming reader's cache stays bounded at 277--821 MB, a sawtooth of one shard at a time, and MemFree tracks the weights as they land.
\end{itemize}
\subsection{Everything on the host counts against the GPU}
On unified memory, every host-side allocation of the measuring process reduces what the GPU can allocate. Two incidents made this concrete:

\begin{enumerate}[leftmargin=*,itemsep=1pt,topsep=2pt]
\item \textbf{A data loader that hung the board.} Our evaluation-data loader materialised the POPE release with a separate copy of each image per question: 9,000 rows, 500 distinct images, 2.6 GB resident.
\begin{itemize}[leftmargin=*,itemsep=1pt,topsep=2pt]
\item On the Orin, with $<$ 1 GB free after the model load, the kernel pushed 2.9 GB into zram (compressed swap held in the same RAM). It thrashed for minutes without the OOM killer firing, so the board looked frozen.
\item The 100 ms power log ruled out the initial suspicion, power delivery (input power $\sim$6 W against a 45 W supply).
\item Storing each image once brings the loader to 281 MB with byte-identical rows. A watchdog now ends any process whose swap growth exceeds 1 GB, turning a hang into a recorded failure.
\end{itemize}
\item \textbf{$\sim$1.6 GB of host-side overhead.} After the model load the measuring process holds $\sim$1.6 GB outside torch's memory pool (Python, the torch/CUDA libraries, the CUDA context). With the model's 4.4 GB and the first forward pass, unpruned LLaVA-1.5-7B NF4 falls \textbf{$\sim$150--300 MB short} on the Orin (see above).
\begin{itemize}[leftmargin=*,itemsep=1pt,topsep=2pt]
\item The 3060 simulation of the Orin (a 6.5 GB cap on VRAM) predicted a fit, because a VRAM cap does not count host memory.
\item This is the documented limitation of capacity-only simulation, now measured: a memory cap emulates capacity pressure, not unified memory.
\end{itemize}
\end{enumerate}
\subsection{What the protocol does about it}
\begin{itemize}[leftmargin=*,itemsep=1pt,topsep=2pt]
\item \emph{A stated device configuration} (desktop, container, snap and print services disabled; 114 MB of daemon RSS).
\item \emph{The page cache} dropped before every load and run, for reproducibility.
\item \emph{The model loaded before any evaluation data,} asserted by the loader.
\item \emph{Every failure kept as a record,} with its live stage.
\end{itemize}
The comparison runs in the shipped configuration measure how much of the feasibility boundary is configuration (clean runs, with no swapping, out of 5, minimised vs as shipped):

\begin{center}\footnotesize
\begin{tabularx}{\linewidth}{@{}>{\raggedright\arraybackslash}X>{\raggedright\arraybackslash}X>{\raggedright\arraybackslash}X@{}}
\toprule
configuration & minimised & as shipped \\
\midrule
unpruned & 0/5 & 0/5 \\
ToMe @192 / 128 / 64 & 5/5, 5/5, 4/5 & 2/5, 2/5, 1/5 \\
DivPrune @192 / 128 / 64 & 5/5, 4/5, 5/5 & 1/5, 3/5, 2/5 \\
FastV @192 / 128 & 5/5, 5/5 & 0/5, 1/5 \\
random @192 / 128 & 5/5, 5/5 & 3/5, 4/5 \\
\bottomrule
\end{tabularx}
\end{center}
The services alone move FastV@192 from 0/5 to 5/5 and DivPrune@192 from 1/5 to 5/5. On this board, part of what a paper would report as a method's feasibility is the host's configuration, which is why ours is stated and asserted.

\begin{figure}[h]\centering\includegraphics[width=\linewidth,height=0.62\textheight,keepaspectratio]{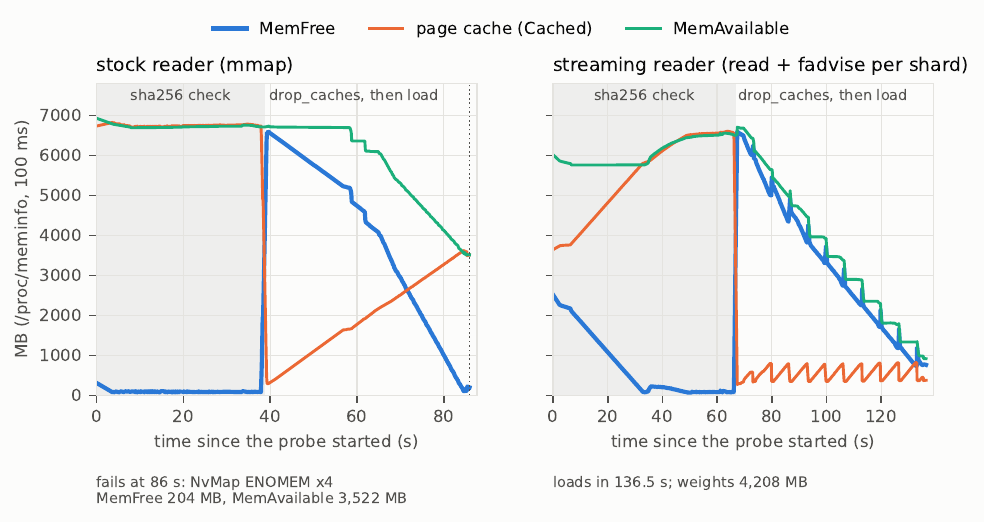}\caption{\textbf{The checkpoint's page cache competes with the GPU on unified memory.} Jetson Orin Nano 8 GB, LLaVA-1.5-7B NF4, \texttt{/\allowbreak{}proc/\allowbreak{}meminfo} sampled every 100 ms during one load with each reader. The shaded phase is the sha256 check reading the files; the loader's \texttt{drop\_caches} ends it. \emph{Stock reader (mmap of the single 4.5 GB file):} the page cache climbs 295 $\to$ 3,515 MB while MemFree falls to 204 MB. The load fails at 86 s (NvMap ENOMEM $\times$4) with MemAvailable still at 3,522 MB: the GPU allocator needs physically free pages and does not force the cache to be reclaimed. \emph{Streaming reader (same bytes, 11 shards, copy-close-fadvise):} the cache stays at 277--821 MB, one shard at a time, and the model loads in 136.5 s (weights 4,208 MB).}\label{fig:supp-orin_load_pagecache}\end{figure}
\begin{figure}[h]\centering\includegraphics[width=\linewidth,height=0.62\textheight,keepaspectratio]{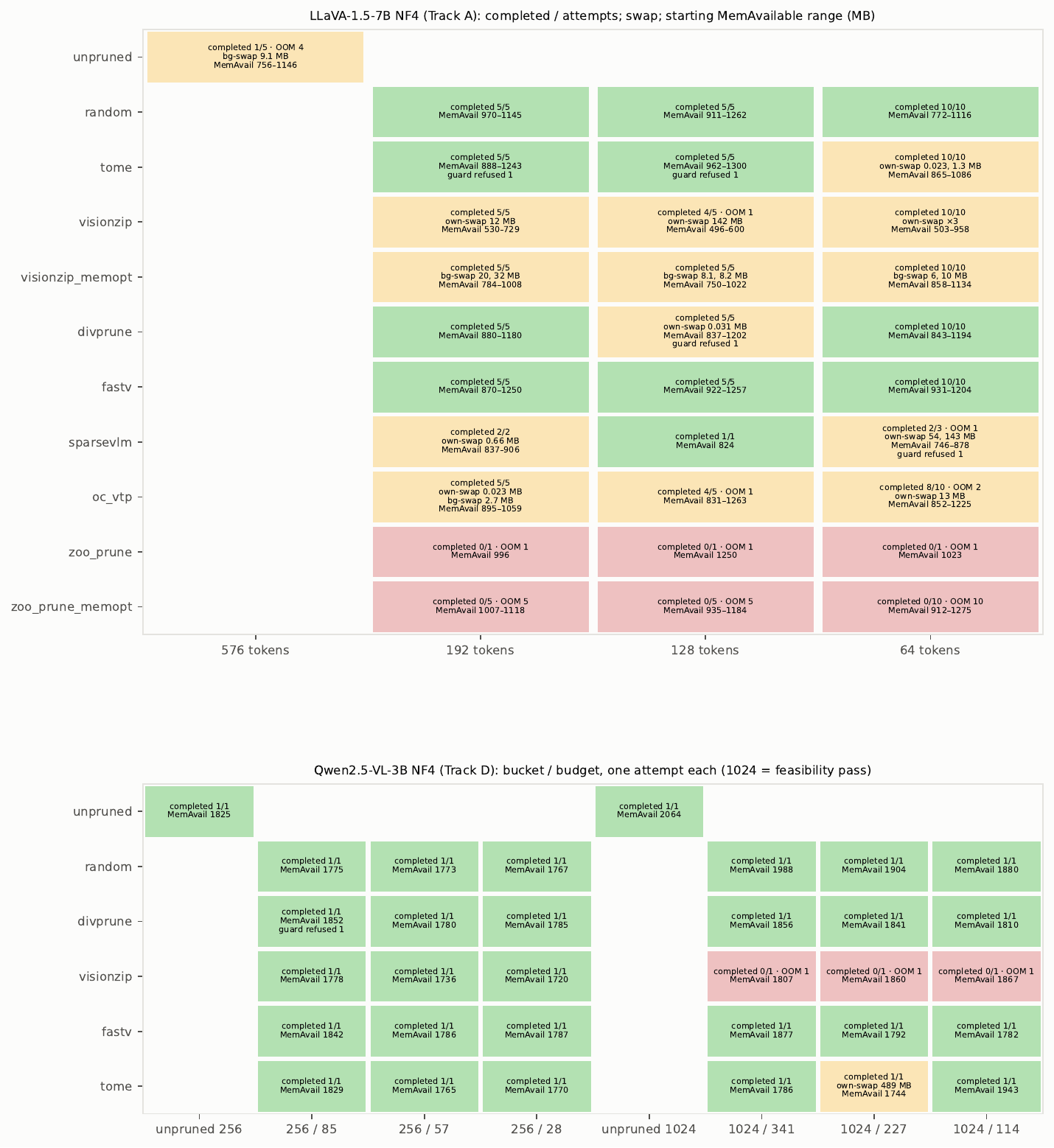}\caption{\textbf{Feasibility on an 8 GB unified-memory edge board.} Jetson Orin Nano 8 GB in the stated (minimised) configuration. Each cell gives completions (own- and background-swap runs count as completions, labelled) and OOMs out of attempts, the guard refusals, and the range of starting MemAvailable. Top: LLaVA-1.5-7B NF4, the Track A boundary repeats plus the five repeats and SparseVLM's Track A under the final protocol. Bottom: Qwen2.5-VL-3B NF4, Track D at the 256 bucket and the 1024 feasibility pass, one attempt each. Configurations near the memory ceiling are run five times and reported as a rate, not a binary. \emph{Unpruned:} 1 of 5 completed, but with background swap above the 2 MB threshold (\texttt{SWAP\_BACKGROUND}), so it has no clean run; the other 4 ran out of memory in the first LLM forward pass. \emph{ZOO-Prune:} the released order and the memory-optimised one both run out of memory in selection, every attempt (0 / 1 and 0 / 5--10). \emph{At the edge:} OC-VTP (4 / 5 at 128, 8 / 10 at 64), SparseVLM@64 (2 / 3, both with its own pages swapped) and VisionZip@128 (4 / 5) complete on some attempts and not others. Their feasibility is a rate, not a yes / no. \emph{Qwen at 1024:} the released VisionZip, on its eager path, runs out of memory at all three budgets (its FlashAttention-2 path, whose vision stage peaks 4,369 MiB against the eager path's 5,414 MiB on the RTX 3090, has no build for the Orin and was not run there); ToMe@227 completes only by swapping its own process.}\label{fig:supp-orin_feasibility}\end{figure}

\FloatBarrier
\section{Qwen2.5-VL}\label{sec:supp-qwen}
\subsection{Setup}
Qwen2.5-VL-3B-Instruct at NF4 (one canonical checkpoint, hash-verified on every device), POPE prompts, two token buckets with exact visual-token counts (256 and 1,024), and three retention ratios matching OC-VTP's Qwen table (33.3 / 22.2 / 11.1\%). Six methods:

\begin{itemize}[leftmargin=*,itemsep=1pt,topsep=2pt]
\item unpruned and random (controls);
\item DivPrune, \textbf{our adaptation}: its authors released no Qwen code. Its selection runs unchanged on Qwen's projected features; kept tokens keep their original 3-D positions (on LLaVA, as upstream, positions are re-packed);
\item VisionZip, \textbf{an adaptation at our budgets}: the code is first-party, but our dominant / contextual split (27:5, VisionZip's LLaVA split) differs from the release's fixed 0.65 / 0.05; its ViT runs the released eager path. The registered \texttt{fixed5} sensitivity row (the release's contextual count) moves POPE F1 by $-$0.19 to +1.87 (below);
\item FastV and ToMe, our documented adaptations.
\end{itemize}
Kept tokens keep their original 3-D M-RoPE positions, and decoding continues from the unpruned maximum, for every method. VisionZip's own glue shifts every decoded token's position back by the number of pruned tokens (it keeps the full-sequence position offset); we use the uniform rule instead; the paired test with the release's glue changes no POPE answer (below). Every canonical row's cost-model prediction was committed \textbf{before} that row ran; the diagnostic rows below (the RTX 3090 fast-path session and the fp32-merge ToMe variant) were not registered and are not scored.

\subsection{The finding: a framework artefact decides the ranking}
In the canonical environment (transformers 4.49, torch 2.5.1), Qwen2.5-VL's vision encoder hands \texttt{scaled\_dot\_product\_attention} 3-D tensors. torch refuses both fused kernels for that rank and falls back to its \textbf{math} backend, which by default computes in \textbf{fp32}, over the full masked S$\times$S, in all 32 blocks. Nothing in a FLOP count sees this. Its consequences:

\begin{center}\footnotesize
\begin{tabularx}{\linewidth}{@{}>{\raggedright\arraybackslash}X>{\raggedright\arraybackslash}X>{\raggedright\arraybackslash}X>{\raggedright\arraybackslash}X>{\raggedright\arraybackslash}X@{}}
\toprule
device & bucket & ViT, default SDPA path & ViT, VisionZip (released eager, fp16) & ViT, ToMe (ours, merges after block 7) \\
\midrule
RTX 3060 & 256 & 211 ms & 159 ms & 131--156 ms \\
RTX 3060 & 1024 & 1,956--2,095 ms & 1,309--1,339 ms & 1,025--1,285 ms \\
RTX 3090 & 1024 & $\sim$809 ms & 548 ms & 458--559 ms \\
RTX 4060 Ti & 256 & 175 ms & 127 ms & 115--131 ms \\
Jetson Orin & 256 & 611 ms & \textbf{674 ms} & 438--502 ms \\
\bottomrule
\end{tabularx}
\end{center}
\begin{itemize}[leftmargin=*,itemsep=1pt,topsep=2pt]
\item \emph{The eager path inverts the usual ``attention tax''} on the 3060 and the 3090. VisionZip's released code is fast there because it forces eager attention.
\item \emph{The inversion itself reverses on the Orin.}
\item \emph{ToMe's merging shrinks the quadratic fp32 term} and is fastest everywhere we measured under the default ViT backend (not once every method is on its fast path, below).
\end{itemize}
At 1,024 tokens on the 3060 the vision encoder is $\sim$55--60\% of end-to-end time, so it orders the methods (summed stage times): ToMe 2.20--2.50 s, then VisionZip 2.57--2.63 s, then the rest 3.16--3.38 s, then unpruned 3.63 s.

\textbf{ToMe on Qwen is an adaptation row}. Blocks 0--7 always run on all patches, so its ViT savings are structurally smaller than ToMe-on-CLIP's. Part of its Qwen win comes from shrinking the fp32 math-path attention above, which is quadratic in tokens. That is a framework interaction, not purely the method.

\textbf{Library-version contingency.} The artefact exists in transformers 4.49--4.52.x. 4.53 passes 4-D tensors, which makes the fused kernels eligible. From 4.54, the vision attention is computed per window with no dense mask. The counterfactual (4-D tensors, 4.49 otherwise; diagnostic rows, never canonical) measures how much of the lead remains:

\begin{itemize}[leftmargin=*,itemsep=1pt,topsep=2pt]
\item \emph{4060 Ti:} the default ViT is 2.0$\times$ slower than the fused path at 256 tokens and 3.7$\times$ at 1024. \textbf{VisionZip's lead was entirely the artefact:} in our environment its released ViT runs eager (its FA2 path needs flash-attn, outside the canonical environment; measured separately below) and does not change, so at 1024 it goes from 759 ms faster than random to 707 ms slower, the slowest row. \textbf{ToMe's lead is real but smaller:} its ViT gain shrinks from 738--987 ms to 139--199 ms at 1024 (5--10 ms at 256). Counterfactual e2e order at 1024: ToMe $<$ random $<$ unpruned $<$ VisionZip.
\item \emph{Orin, 256:} the artefact is 1.24$\times$. ToMe's gain survives (61--110 ms under the counterfactual), and VisionZip is slower than the default ViT either way.
\item \emph{Not measured:} the 4.54+ per-window form.
\end{itemize}
\textbf{Every method on its fast path (RTX 3090, NF4, one session, single runs).} VisionZip gets the release's FlashAttention-2 ViT (flash-attn from a side folder, labelled; one dtype adaptation: the rotary cos / sin in the activation dtype, as the authors' loading gives); unpruned, random, DivPrune and FastV get transformers' own FlashAttention-2 vision forward; ToMe, whose size-weighted attention cannot take that backend, keeps the sdpa4d counterfactual. End to end at 1024 tokens (retentions 33.3 / 22.2 / 11.1 \%):

\begin{center}\footnotesize
\begin{tabularx}{\linewidth}{@{}>{\raggedright\arraybackslash}X>{\raggedright\arraybackslash}X>{\raggedright\arraybackslash}X@{}}
\toprule
method, backend & e2e ms & vision encoder ms \\
\midrule
unpruned, default (3-D SDPA) & 2,397.0 & 808.8 \\
VisionZip, eager (canonical row) & 2,050.3 / 2,066.5 / 2,056.0 & 548.2--548.7 \\
VisionZip, its FA2 & 1,690.0 / 1,681.6 / 1,713.1 & 162.0--164.4 \\
VisionZip, its FA2 + the release's cache flush & 1,673.8 / 1,668.9 / 1,689.0 & 133.5--133.8 \\
random, ViT FA2 & 1,662.5 / 1,677.4 / 1,644.0 & 127.8--128.2 \\
DivPrune, ViT FA2 & 1,670.9 / 1,649.5 / 1,666.4 & 128.0--128.1 \\
FastV, ViT FA2 & 1,674.6 / 1,665.2 / 1,660.9 & 127.6--128.3 \\
unpruned, ViT FA2 & 1,745.1 & 128.3 \\
ToMe, sdpa4d (its fastest) & 1,782.4 / 1,760.3 / 1,763.7 & 229.7--262.8 \\
\bottomrule
\end{tabularx}
\end{center}
\begin{itemize}[leftmargin=*,itemsep=1pt,topsep=2pt]
\item The pruned methods on FA2 lie within 4.2 \% of one another, mostly under the 3.6 \% single-run caveat: VisionZip's lead was the backend, not its selection. At 256 tokens the pruned methods on their fast paths are within 3.1 \%.
\item \emph{The release's per-step cache flush} (\texttt{torch.cuda.empty\_cache()} before every LLM call, which our loop omits): +0.14 to +0.47 \% at 256 and $-$0.08 to +1.22 \% at 1024 against the canonical row, inside run-to-run noise.
\item \emph{Accuracy (POPE 1,500, RTX 3090):} VisionZip's FA2 path is within 0.51 F1 of its eager path at every budget, with 1,491--1,499 of 1,500 answers identical. The release's own contextual count (\texttt{fixed5}) moves F1 by $-$0.19 to +1.87 (at 256 / 28 tokens: 76.16 against our split's 74.29; random on the same RTX 3090 scores 77.18, so VisionZip is below random at 28 tokens under either split). The release's decode positions change no answer (1,500 / 1,500 identical): POPE's one-word answer is decided before any decoded position is used.
\end{itemize}
The Qwen ranking we measure is therefore contingent on the library version as well as on the hardware, and how much of it is library depends on the device.

\subsection{Hardware contingency at the same bucket}
At 256 tokens the method spread is $\sim$13\% of e2e on the 3060 but $\sim$3\% on the 3090.

\begin{itemize}[leftmargin=*,itemsep=1pt,topsep=2pt]
\item \emph{Why the 3090 collapses:} its decode is host-bound (45 ms/token vs the 3060's 35, from a slower host issue rate in its VM). Decode is $\sim$89\% of its e2e, and the vision stage, where methods differ, is small there ($\sim$101 ms).
\item \emph{Which method ``wins'' depends on where the device's bottleneck sits.}
\item \emph{FastV is slowest on the Orin and the 3090:} its eager LLM layer runs at every decode step, and decode is host-bound on both.
\end{itemize}
\subsection{The cost model, prospectively}
The frozen model was scored against registrations made before each row ran:

\begin{center}\footnotesize
\begin{tabularx}{\linewidth}{@{}>{\raggedright\arraybackslash}X>{\raggedright\arraybackslash}X>{\raggedright\arraybackslash}X>{\raggedright\arraybackslash}X>{\raggedright\arraybackslash}X>{\raggedright\arraybackslash}X>{\raggedright\arraybackslash}X@{}}
\toprule
device & bucket & vision & select & prefill & decode & rank $\tau$ (threshold) \\
\midrule
RTX 3060 & 256 & $\times$ 58\% & $\times$ 108\% & $\times$ 29\% & \checkmark{} 7\% & $\times$ 0.07 (0.68) \\
RTX 3060 & 1024 & $\times$ 84\% & $\times$ 118\% & $\times$ 4.7\% & \checkmark{} 9\% & $\times$ 0.57 (0.68) \\
RTX 3090 (v3.1) & 256 & \checkmark{} 14\% & $\times$ 127\% & $\times$ 12\% & \checkmark{} 12\% & $\times$ 0.09 (0.39) \\
RTX 3090 (v3.1) & 1024 & $\times$ 61\% & $\times$ 141\% & $\times$ 11\% & \checkmark{} 14\% & \textbf{\checkmark{} 0.45} (0.39) \\
Jetson Orin & 256 & \checkmark{} 17\% & \checkmark{} 86\% & $\times$ 31\% & \checkmark{} 27\% & $\times$ 0.52 (0.73) \\
RTX 4060 Ti & 256 & \checkmark{} 31\% & \checkmark{} 88\% & $\times$ 32\% & \checkmark{} 10\% & $\times$ 0.40 (0.75) \\
RTX 4060 Ti & 1024 & $\times$ 83\% & \checkmark{} 95\% & \checkmark{} 6.7\% & \checkmark{} 10\% & $\times$ 0.52 (0.75) \\
\bottomrule
\end{tabularx}
\end{center}
($\times$ = rejected under the registered rule: the median abs. relative error exceeds 2$\times$ the device's in-sample median; the rank test is rejected if $\tau$ $<$ 2$\tau_{\mathrm{in}}$ $-$ 1.)

\begin{itemize}[leftmargin=*,itemsep=1pt,topsep=2pt]
\item \emph{Decode transfers on every device.}
\item \emph{Selection,} scored on three rows per cell and at most 26 ms of a 1.3--6.8 s run, also misses in 4 of 7 cells; the misses that move end-to-end time, and that the main text counts, are in prefill (6 of 7) and vision (4 of 7).
\item \emph{Vision fails wherever the fp32 math path dominates.} The model counts windowed fp16 FLOPs; the hardware executes full masked fp32 attention (GPU-bound, not host-bound).
\item \emph{We report these verdicts as registered.} The explanation is a diagnosis written after the fact, never a refit (the frozen model stays unchanged; its only change, v3.1 (Sec. I.1), is a pre-declared fix for the RTX 3090's missing kernel descriptors; the RTX 3090 (v3.1) rows are scored with it).
\end{itemize}
\subsection{Accuracy (POPE, the registered 1,500 questions)}
Each bucket's rows run on one device, paired. The 256 bucket ran on the RTX 4060 Ti; the ToMe pair (original and variant) was re-run with unpruned on the RTX 3090 after the 4060 Ti was handed back, and that device change is disclosed. The 1024 bucket ran on the RTX 3060.

\begin{center}\footnotesize
\begin{tabularx}{\linewidth}{@{}>{\raggedright\arraybackslash}X>{\raggedright\arraybackslash}X>{\raggedright\arraybackslash}X>{\raggedright\arraybackslash}X>{\raggedright\arraybackslash}X>{\raggedright\arraybackslash}X>{\raggedright\arraybackslash}X>{\raggedright\arraybackslash}X>{\raggedright\arraybackslash}X@{}}
\toprule
bucket & budget & unpruned & random & DivPrune & VisionZip & FastV & ToMe, released kernel: F1 (NaN answers / 1,500) & ToMe, fp32 merge (labelled variant) \\
\midrule
256 & 85 & 84.91 & 82.50 & 84.91 & 84.94 & 83.22 & 81.80 (1); 3090: 81.14 (8) & 3090: 81.41 (0) \\
256 & 57 &  & 80.64 & 83.31 & 81.70 & 80.71 & 80.63 (26); 3090: 80.36 (36) & 3090: 81.45 (0) \\
256 & 28 &  & 77.27 & 79.51 & 74.76 & 69.94 & 75.70 (130); 3090: 75.32 (137) & 3090: 78.26 (0) \\
1024 & 341 & 86.50 & 85.74 & 85.36 & 86.86 & 86.46 & \textbf{74.96 (249)} & 85.04 (0) \\
1024 & 227 &  & 84.15 & 85.96 & 85.25 & 85.08 & \textbf{62.09 (558)} & 84.40 (0) \\
1024 & 114 &  & 81.69 & 83.20 & 84.24 & 80.12 & \textbf{31.56 (1,087)} & 81.97 (0) \\
\bottomrule
\end{tabularx}
\end{center}
\textbf{ToMe's released fp16 merge is numerically unsafe on Qwen2.5-VL.} ToMe's \texttt{merge\_wavg} (unchanged) forms a size-weighted sum in the activation dtype. At Qwen's 3rd and 4th global blocks the activations reach $\sim$10$^4$, and the sums exceed fp16's 65,504. One inf then spreads through attention as NaN, and the model emits token 0 (``!!!'') instead of an answer. A read-only diagnostic matched every NaN answer to a non-finite merge output. On CLIP (Track A) the activations stay far smaller and the same kernel never overflows. This is an implementation-vs-method finding: the method's published kernel fails on a model with a larger activation scale. Borderline sums make the count device-dependent (8 vs 1 at 256 / 85).

The labelled variant upcasts only the merge sum to fp32 and casts back. It removes every NaN answer, and ToMe then declines with budget like the other rows. Its latency changes by $-$3.6 \% to +3.4 \% on the RTX 3060, RTX 3090 and Jetson Orin, within run-to-run noise. It was not measured on the RTX 4060 Ti, which was no longer available. The released kernel's rows are reported as measured, with their NaN counts. The variant sits beside them and never replaces them.

\FloatBarrier
\section{The NPU and sustained load}\label{sec:supp-npu}
\subsection{What runs on the NPU}
The QCS6490's NPU cannot run a 7B decoder: Qualcomm's LLM tooling needs Hexagon v73+, and v68 refuses a MatMul of two 16-bit activations. We therefore run what LLaVA-1.5 needs from its vision side: the CLIP ViT-L/14-336 tower to layer $-$2 (577 tokens, CLS included), compiled to a static-shape QNN graph.

\begin{itemize}[leftmargin=*,itemsep=1pt,topsep=2pt]
\item \emph{Precision:} w8a16 with 8-bit inputs to every activation$\times$activation MatMul (the only mix v68 accepts for attention; fixed before the run).
\item \emph{Toolchain:} local QAIRT 2.50.40 (converter on the PC, \texttt{qai-appbuilder} on the board).
\item \emph{Inputs:} the GPU pipeline's own preprocessed tensors, so NPU latency is \textbf{encoder only}. It is compared only with the GPUs' \texttt{vision\_encoder} stage, which also excludes preprocessing.
\item \emph{Measurement:} the same harness entry point as every GPU number (\texttt{measure()}), wall clock (no device-side timer exists), 10 warm-up and 50 measured inferences per run.
\begin{itemize}[leftmargin=*,itemsep=1pt,topsep=2pt]
\item \textbf{Each row is run 5 times, each run an independent process started from the recorded idle temperature.} The reported value is the \textbf{median of the run medians, with the range across runs}.
\item Within-run IQR understates NPU latency uncertainty, and the gap grows across sessions:
\begin{itemize}[leftmargin=*,itemsep=1pt,topsep=2pt]
\item within one session, the five runs of a row span 0.4--3.7 \%;
\item across sessions (21 unpruned runs over two days, including a power-outage reboot, runs with and without the power monitor), the run medians span 560.4--596.8 ms ($\sim$6.5 \%);
\item both are wider than a typical single run's IQR (0.44--3.37 \%).
\end{itemize}
\end{itemize}
\item \emph{Energy:} the board's battery-manager V$\cdot$I, which tracks load but is not whole-board power; it is compared only within the QCS6490.
\end{itemize}
\subsection{Which methods can run on a static NPU graph at all}
Of Track E's 13 rows, only graphs with fixed shapes and no data-dependent control flow can compile for v68. Each was attempted; the failures are results:

\begin{center}\footnotesize
\begin{tabularx}{\linewidth}{@{}>{\raggedright\arraybackslash}X>{\raggedright\arraybackslash}X>{\raggedright\arraybackslash}X@{}}
\toprule
row & outcome & why \\
\midrule
unpruned & measured &  \\
ToMe, static schedule (192 / 128 / 64) & measured & fixed r per layer, export-safe merge \\
ToMe, dynamic (192 / 128 / 64) & measured & static output shape; the merge's 69 \texttt{ScatterElements} run on the HTP \\
VisionZip (192 / 128 / 64) & \textbf{released implementation does not export} & its released selection creates a data-dependent tensor size; ONNX lowering fails (``can only constrain range for SymInt'') \\
OC-VTP (192 / 128 / 64) & \textbf{released implementation does not export} & its released selection lives in forward hooks that \texttt{torch.export} cannot trace; exporting it would need a re-implementation \\
\bottomrule
\end{tabularx}
\end{center}
A method's eligibility for an NPU is therefore a property of its implementation, not of its FLOP count. Of the encoder-side methods in our set, only ToMe reaches the accelerator, with its released (dynamic) merge as well as with our static schedule; VisionZip and OC-VTP do not export.

\subsection{Latency and energy}
\begin{center}\footnotesize
\begin{tabularx}{\linewidth}{@{}>{\raggedright\arraybackslash}X>{\raggedright\arraybackslash}X>{\raggedright\arraybackslash}X>{\raggedright\arraybackslash}X@{}}
\toprule
row & NPU encoder, median of 5 run medians [range] & RTX 3060 encoder (Track E session) & energy per image$\ast$ (median of 5) \\
\midrule
unpruned & 578.6 ms [577.1--579.2] & 23.2 ms & 1.52 J \\
ToMe static @192 & 507.8 ms [506.0--524.5] & 21.8 ms & 1.33 J \\
ToMe static @128 & 422.4 ms [419.9--434.5] & 20.2 ms & 1.08 J \\
ToMe static @64 & 389.3 ms [388.3--396.2] & 17.4 ms & 1.01 J \\
ToMe dynamic @192 & 510.8 ms [509.1--519.8] & 20.6 ms & 1.33 J \\
ToMe dynamic @128 & 424.3 ms [419.9--433.5] & 18.8 ms & 1.13 J \\
ToMe dynamic @64 & 387.4 ms [386.0--396.7] & 17.4 ms & 1.02 J \\
\bottomrule
\end{tabularx}
\end{center}
$\ast$ battery-manager V$\cdot$I, not whole-board; comparable only within this device. The RTX 3060 column comes from the Track E session; the Track A grid in the main text measured 23.6 ms unpruned and 17.8--20.8 ms with ToMe. Latency rows carry this label: the temperature and clock monitor ran only for roughly the first 27 s of each process (a recording fault). The registered overhead re-test found no overhead, so they remain the latency of record.

Static ToMe saves more on the NPU ($-$12.2 / $-$27.0 / $-$32.7 \%, medians of run medians) than on the 3060's GPU ($-$6 / $-$13 / $-$25 \%). Every NPU saving is well outside both the within-session range ($\le$ 3.7 \%) and the cross-session range ($\sim$6.5 \%). Dynamic ToMe costs the same as static at each measured budget (510.8 vs 507.8 ms at 192; 424.3 vs 422.4 ms at 128; 387.4 vs 389.3 ms at 64; overlapping ranges), so the NPU speed is not specific to our static patch.

\subsection{Accuracy: what the NPU encoder does to answers}
Validity is the pre-registered task test: POPE answers from the NPU encoder's features, compared with the fp32 reference. Labels follow the registered wording rule exactly.

\begin{itemize}[leftmargin=*,itemsep=1pt,topsep=2pt]
\item \textbf{Unpruned: accuracy-preserving.} 32 of 1,500 answers change, against 0 for the GPU fp16-vs-fp32 reference. The $\Delta$F1 95\% CI [$-$0.82, 0.81] contains 0.
\item \textbf{ToMe static @128: measured on a non-functional encoder.} Accuracy 51.73\%, yes-ratio 1.1\%, F1 4.23. It meets the registered criterion: accuracy $\le$ 55\% and yes-ratio outside [10\%, 90\%].
\item \textbf{ToMe static @192 and @64: not labelled non-functional.} Accuracy 55.20\% and 56.67\% are above the registered 55\% clause, so the label does not apply. The facts:
\end{itemize}
\begin{center}\footnotesize
\begin{tabularx}{\linewidth}{@{}>{\raggedright\arraybackslash}X>{\raggedright\arraybackslash}X>{\raggedright\arraybackslash}X>{\raggedright\arraybackslash}X@{}}
\toprule
row & F1 & yes-ratio & answers changed of 1,500 \\
\midrule
ToMe static @192 & 17.24 & 4.9\% & 581 \\
ToMe static @64 & 22.43 & 6.6\% & 570 \\
\bottomrule
\end{tabularx}
\end{center}
\begin{itemize}[leftmargin=*,itemsep=1pt,topsep=2pt]
\item \textbf{ToMe dynamic (the released kernel) @192 and @128: measured on a non-functional encoder.} Accuracy 52.20\% / 52.00\%, yes-ratio 1.6\% / 1.7\%, F1 6.03 / 5.76. \textbf{@64: not labelled non-functional.} Accuracy 55.40\% is above the 55\% clause; F1 18.51, yes-ratio 5.5\%. The registered label is withheld only by its accuracy clause; with F1 18.51 against the reference's 83.91 this encoder, like the other two, is unusable.
\begin{itemize}[leftmargin=*,itemsep=1pt,topsep=2pt]
\item These are paired against the fp32 GPU run of the SAME graph: 630 / 658 / 577 of 1,500 answers change, and the $\Delta$F1 CIs lie between $-$82.25 and $-$61.50.
\item The reference is reproducible: two fp32 GPU runs differ in 0 / 0 / 1 answers.
\item The failure was predicted before any result. The released kernel's \texttt{-inf} survives export, and calibration takes $-$FLT\_MAX as the range of the merge scores. Every real score then quantises to one code, so merges are decided by position, not content.
\item The NPU outputs are also far off in scale: per-token mean $-$7 and sd $\sim$10, against 0.08 and 0.8 on the GPU. That is consistent with the $-$FLT\_MAX ranges reaching beyond the score tensors (138 tensors carry them).
\end{itemize}
\end{itemize}
\textbf{Mechanism.} The failure is ToMe's merge decisions, not the encoder:

\begin{itemize}[leftmargin=*,itemsep=1pt,topsep=2pt]
\item \emph{Below the resolution of the score MatMul.} The decisions fall below the resolution of the 8-bit score MatMul that v68 forces. The top-30 candidate scores span only 0.0064, so 8 of layer 0's 22 merges pick different tokens than in fp32.
\item \emph{Not the encoder.} The unpruned encoder at the same precision is preserved.
\item \emph{Precision, not runtime, decides what can run.} The same quantisation that makes attention loadable on v68 removes the score resolution ToMe's matching needs.
\item \emph{Latency is unaffected.} The ToMe latency rows are independent of the fault: latencies from the first export and from the re-export are indistinguishable within the run-to-run spread.
\end{itemize}
\subsection{Sustained load (Track F)}
Each graph ran continuously from the board's idle (47--48 $^\circ$C, unpinned, schedutil governor):

\begin{center}\footnotesize
\begin{tabularx}{\linewidth}{@{}>{\raggedright\arraybackslash}X>{\raggedright\arraybackslash}X>{\raggedright\arraybackslash}X>{\raggedright\arraybackslash}X>{\raggedright\arraybackslash}X@{}}
\toprule
graph & duration & NSP start $\to$ peak $\to$ end & steady (60-s means) & latency first / last 5 min \\
\midrule
unpruned & 60 min & 47.1 $\to$ 80.6 $\to$ 72.8 $^\circ$C & from 11 min, at 73.9 $^\circ$C & 622.99 / 623.28 ms (+0.05 \%) \\
static ToMe @192 & 30 min & 47.9 $\to$ 77.1 $\to$ 71.6 $^\circ$C & from 10 min, at 71.4 $^\circ$C & 539.83 / 539.65 ms ($-$0.03 \%) \\
static ToMe @128 & 30 min & 48.3 $\to$ 78.7 $\to$ 68.9 $^\circ$C & from 10 min, at 73.9 $^\circ$C & 453.13 / 453.21 ms (+0.02 \%) \\
static ToMe @64 & 30 min & 47.9 $\to$ 77.5 $\to$ 71.3 $^\circ$C & from 17 min, at 72.4 $^\circ$C & 415.49 / 415.24 ms ($-$0.06 \%) \\
\bottomrule
\end{tabularx}
\end{center}
The NPU reaches a plateau about 24--27 $^\circ$C above idle within 10--17 minutes, holds its 1,440 MHz clock throughout, and shows no latency drift. Track F latencies run 6--8 \% above the Track E medians of record (a different session; Track F runs unpinned) and are compared only within Track F. Ambient was not recorded, so these are rises above the device's own idle, not absolute comparisons with the other devices. The raw 0.5-s temperature samples swing $\pm$4--5 $^\circ$C within the inference cycle, so ``steady'' is read on 60-s means.

\textbf{The other devices under sustained load.} The same 30-minute protocol, clocks unpinned, ran on the Orin Nano and the two cheaper desktop GPUs at 64 tokens:

\begin{center}\footnotesize
\begin{tabularx}{\linewidth}{@{}>{\raggedright\arraybackslash}X>{\raggedright\arraybackslash}X>{\raggedright\arraybackslash}X>{\raggedright\arraybackslash}X>{\raggedright\arraybackslash}X@{}}
\toprule
device & clean runs & latency drift, first vs last 5 min & rise above idle & notes \\
\midrule
Orin Nano & 5: random, ToMe, DivPrune, FastV, VisionZip-memopt & $-$0.03 to +0.21 \% & 17.7--19.8 $^\circ$C, steady after 133--307 s & GPU clock stayed at 918 MHz; unpruned ran out of memory; the released VisionZip swapped in one attempt and ran out of memory in another; FastV was refused twice by the memory guard before its clean run \\
RTX 4060 Ti & 12: unpruned and five methods, two passes & 0.00 to +0.16 \% & 18--23 $^\circ$C & clock 2,610 MHz throughout \\
RTX 3060 & 7: unpruned and five methods (DivPrune twice) & $-$0.65 to +0.14 \%, except VisionZip@64, +4.92 \% (not explained) & 25--26 $^\circ$C (10 $^\circ$C for one DivPrune run that started warm, at 61 $^\circ$C) & clock 1,815--1,927 MHz \\
\bottomrule
\end{tabularx}
\end{center}
Across these 24 clean runs, the only drift above 1 \% is that single RTX 3060 run.

\FloatBarrier
\section{Further figures: accuracy--latency fronts, ranking, FLOPs, stages}\label{sec:supp-figures}
\begin{figure}[h]\centering\includegraphics[width=\linewidth,height=0.62\textheight,keepaspectratio]{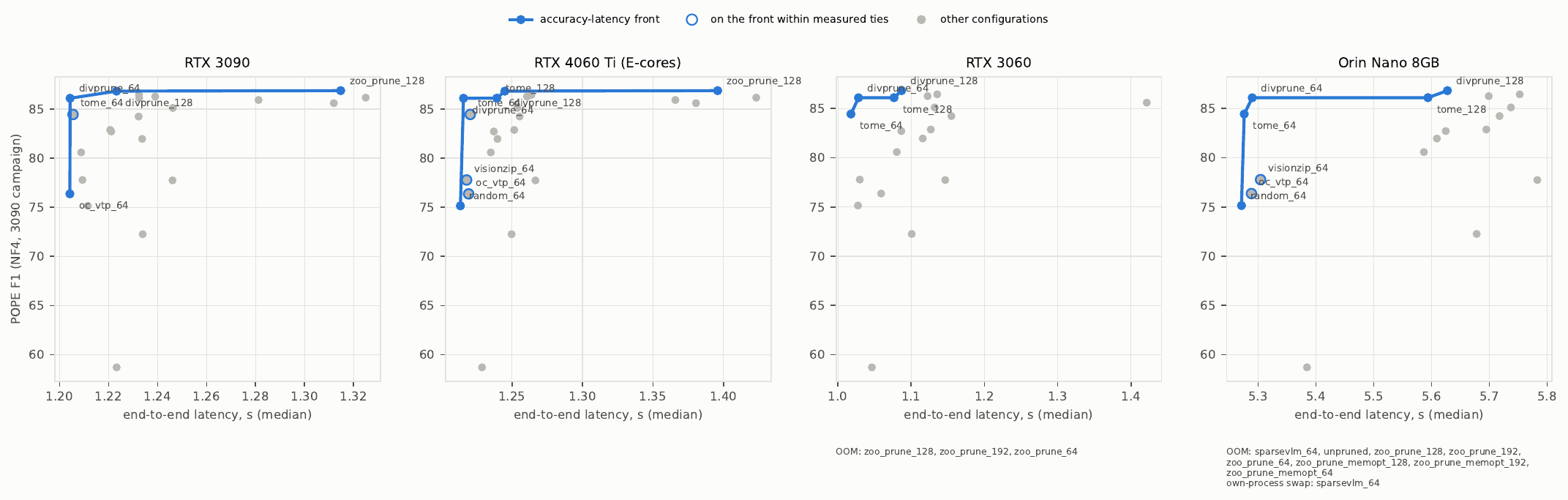}\caption{\textbf{Accuracy--latency Pareto front per device.} POPE F1 (NF4) against median end-to-end latency (bs = 1, 32 decoded tokens), one point per configuration. Blue marks the front. Hollow blue rings are on the front \emph{within measured ties}: the only configurations that beat them are ones they measurably tie with. Configurations without a point carry a note: they ran out of memory, or ran only by swapping the measuring process (\texttt{SWAP\_SELF}, invalid). ZOO-Prune's memory-optimised order selects identically, so it has ZOO-Prune's F1, and is not drawn separately. The front's high-accuracy end is ZOO-Prune on the RTX 3090 and RTX 4060 Ti. On the RTX 3060 the released order runs out of memory; the memory-optimised one runs (1.28--1.34 s, with ZOO-Prune's F1) but is not drawn, so among the drawn rows DivPrune takes the high-accuracy end. On the Orin both orders run out of memory and DivPrune takes its place. On the Orin, unpruned is listed under OOM because it has no clean run: 4 of 5 attempts ran out of memory and the fifth completed with background swap (Fig. 4).}\label{fig:supp-pareto}\end{figure}
\begin{figure}[h]\centering\includegraphics[width=\linewidth,height=0.62\textheight,keepaspectratio]{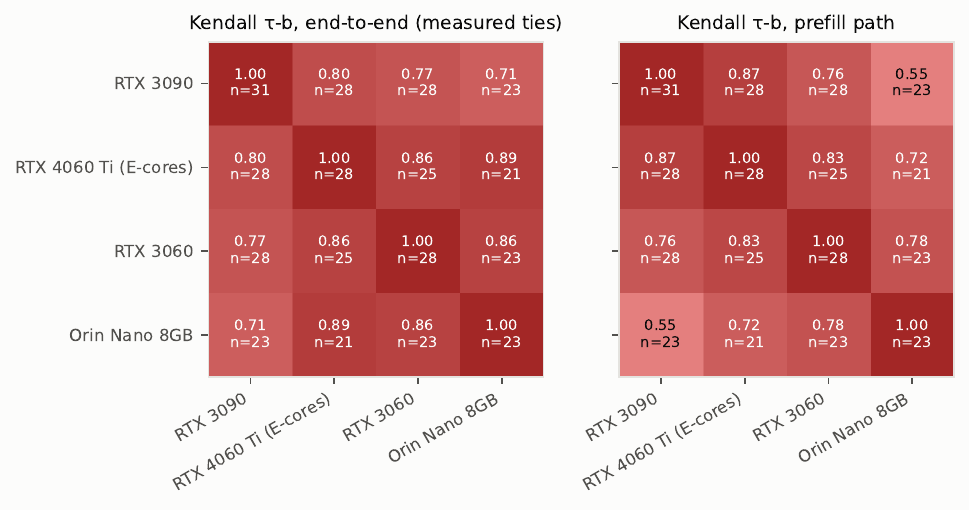}\caption{\textbf{Do devices agree on which configuration is faster?} Kendall $\tau$ between devices' rankings of the configurations each ran validly, on end-to-end and on prefill-path latency; n is the number of shared configurations. End-to-end agreement is Kendall $\tau$-b with each device's measured ties entered pairwise (a tied pair is a tie in that device's ranking); the RTX 3060 has no five-repeat data, so its orderings enter as measured. \emph{End to end:} $\tau$-b 0.71--0.89 across device pairs (3090 vs 3060 0.77, n = 28; 3090 vs Orin 0.71, n = 23). \emph{Prefill path:} $\tau$-b 0.55--0.87; lowest for 3090 vs Orin (0.55, n = 23). \emph{Why end-to-end agreement is higher than prefill-path agreement:} end-to-end latency is dominated by decode, which is host-dispatch-bound at bs = 1 (cost-model section). This holds for five of the six pairs; for the RTX 3090 vs RTX 4060 Ti, end to end (0.80) is below prefill (0.87).}\label{fig:supp-kendall_tau}\end{figure}
\begin{figure}[h]\centering\includegraphics[width=\linewidth,height=0.62\textheight,keepaspectratio]{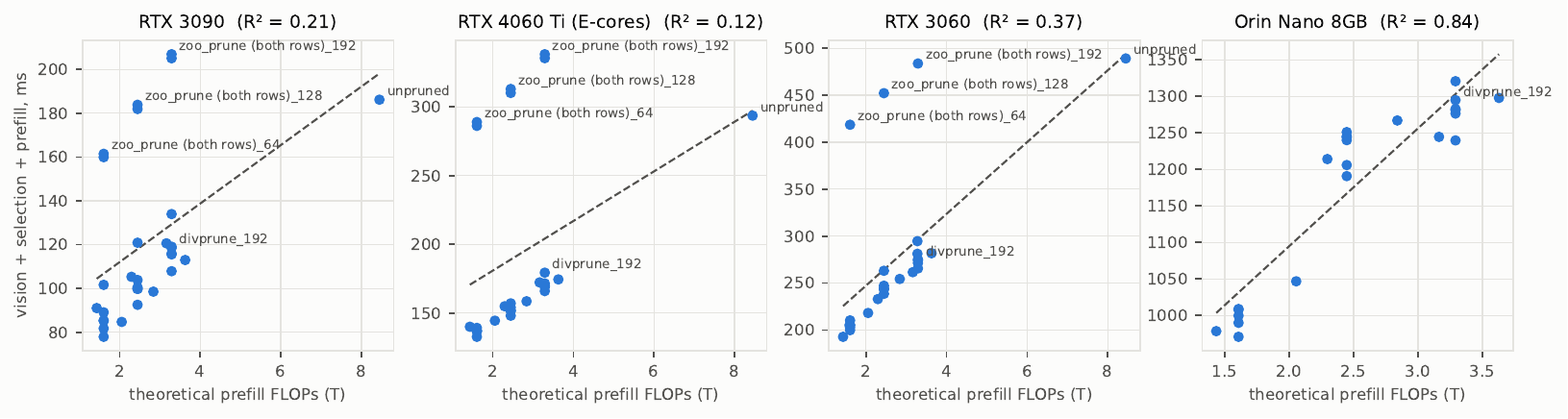}\caption{\textbf{Theoretical FLOPs explain little of measured prefill-path latency on discrete GPUs.} Theoretical prefill FLOPs (vision tower + projector + LLM prefill, counted as the source papers count them, with selection logic excluded) against measured vision + selection + prefill latency, with a least-squares line and R$^2$ per device. \emph{Values:} R$^2$ = 0.21 (RTX 3090), 0.12 (RTX 4060 Ti) and 0.37 (RTX 3060), against 0.84 on the Jetson Orin. Only on the edge board does the FLOPs count track the prefill-path latency. \emph{What breaks the fit:} the outliers are the selection-heavy rows (ZOO-Prune), whose cost no FLOPs count includes.}\label{fig:supp-flops_vs_latency}\end{figure}
\begin{figure}[h]\centering\includegraphics[width=\linewidth,height=0.62\textheight,keepaspectratio]{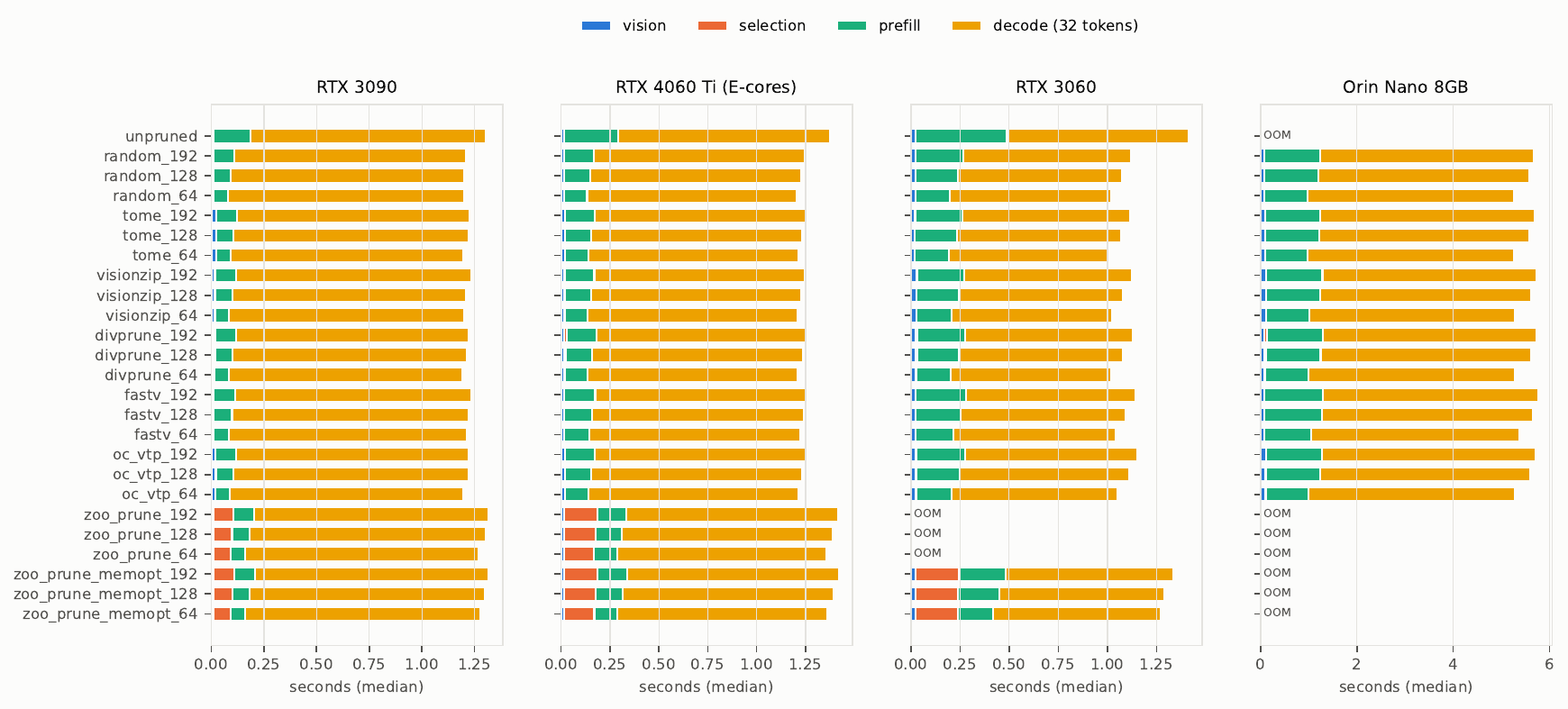}\caption{\textbf{Where the time goes.} Per-configuration stage stacks (vision tower + projector, selection, prefill, 32-token decode) per device (SparseVLM and the memory-optimised VisionZip are not drawn). Missing bars are labelled OOM.}\label{fig:supp-stage_breakdown}\end{figure}

\begin{table}[h]
\centering\small\setlength{\tabcolsep}{4pt}
\fitwidth{\begin{tabular}{@{}lcccc@{}}
\toprule
 & RTX 3090 & RTX 4060 Ti & RTX 3060 & Orin Nano \\
\midrule
RTX 3090 & -- & 0.87 & 0.76 & 0.55 \\
RTX 4060 Ti & 0.80 & -- & 0.83 & 0.72 \\
RTX 3060 & 0.77 & 0.86 & -- & 0.78 \\
Orin Nano & 0.71 & 0.89 & 0.86 & -- \\
\bottomrule
\end{tabular}
}
\caption{Ranking agreement between devices, Kendall $\tau_b$ over the configurations both devices complete. Below
the diagonal: end to end, with ties from five repeats (the RTX 3060 has no five-repeat data, so its orderings enter as
measured). Above: prefill path.}
\label{tab:ranking}
\end{table}

\FloatBarrier
\section{Selection instability and 4-bit non-determinism}\label{sec:supp-determinism}
\subsection{Why it happens}
Token-reduction methods make \textbf{discrete} decisions, such as ToMe's bipartite matching (an argmax over similarities), ZOO-Prune's greedy SADS, or DivPrune's greedy max--min. When two candidates are close, an fp16 difference of one ulp, from a different kernel, a different reduction order or a different GPU, can flip the choice. A flipped merge or selection then changes every later layer's input, so the divergence cascades. The \emph{number} of tokens does not change: every method that prunes before the LLM lands exactly on its budget, which we check at the LLM input on every run (FastV and SparseVLM prune inside the LLM, on their own schedules).

\subsection{Two kinds of instability }
The measured controls split the phenomenon in two. They must be reported separately:

\begin{itemize}[leftmargin=*,itemsep=1pt,topsep=2pt]
\item \textbf{Cross-hardware.} The method is deterministic on one GPU, and still diverges across GPUs: ZOO-Prune's selections and NF4 quantisation scales. ZOO-Prune is deterministic on one GPU only because we seed its perturbation directions per question; the release draws them unseeded.
\begin{itemize}[leftmargin=*,itemsep=1pt,topsep=2pt]
\item \emph{Where ZOO-Prune's divergence comes from.} Not the random directions: with bit-identical CPU-drawn directions the 3060 vs 3090 overlap is 88.51 / 83.42 / 77.09\%. It is the release's fp16 finite difference, \texttt{proj(x + h$\cdot$u) $-$ proj(x $-$ h$\cdot$u)} with h = 0.01 in fp16, which cancels most significant bits, so last-bit GEMM differences between GPUs become percent-level score differences. Run in fp32 (a diagnostic, never a measured row), the 3060 vs 4060 Ti overlap rises from 93.33 / 90.21 / 86.57\% to 99.83 / 99.77 / 99.72\% at 192 / 128 / 64, with 88.6--95.1\% of token sets identical.
\end{itemize}
\item \textbf{Run-to-run.} The method is not deterministic even on one GPU. ToMe's published merge (\texttt{merge\_wavg}) accumulates with CUDA \texttt{scatter\_reduce}. Its atomic adds make the fp16 sums order-dependent, and bipartite matching over near-ties amplifies the difference.
\begin{itemize}[leftmargin=*,itemsep=1pt,topsep=2pt]
\item \emph{Attribution tested:} with \texttt{torch.use\_deterministic\_algorithms(True)} two runs on the RTX 3090 give identical merge partitions and bit-identical layer $-$2 outputs on 1,500 / 1,500 questions at every budget; two default runs differ in 40.4 / 52.6 / 72.2\% of merged groups. The divergence is PyTorch's default kernels, not ToMe's algorithm. Our measured rows keep the defaults, as the release runs.
\end{itemize}
\end{itemize}
\begin{center}\footnotesize
\begin{tabularx}{\linewidth}{@{}>{\raggedright\arraybackslash}X>{\raggedright\arraybackslash}X>{\raggedright\arraybackslash}X>{\raggedright\arraybackslash}X@{}}
\toprule
comparison (1,500 POPE questions) & ZOO-Prune identical selections & ZOO-Prune index overlap, 192 / 128 / 64 & ToMe merged groups differing, 192 / 128 / 64 \\
\midrule
RTX 3060, run vs run & \textbf{1500 / 1500} & 100 / 100 / 100\% & \textbf{41.3 / 54.5 / 73.9\%} \\
RTX 3060 vs RTX 3090 (both sm\_86) & \textbf{0 / 1500} & 88.3 / 83.1 / 76.4\% & 47.9 / 60.9 / 79.2\% \\
3060 / 3090 vs Jetson Orin (sm\_87) & --- (OOM on the Orin) & --- (OOM on the Orin) & 48.1 / 61.2 / 79.9\% (vs 3060); 46.4 / 59.8 / 78.3\% (vs 3090) \\
RTX 3090 vs A100 (sm\_80) & 0 / 1500 & 88.39 / 83.32 / 76.82\% & 47.0 / 59.9 / 78.3\% \\
\bottomrule
\end{tabularx}
\end{center}
\textbf{DivPrune.} Run to run on the RTX 3090: identical selections on 1500 / 1500 questions at every budget. RTX 3090 vs A100: identical on 7 / 33 / 86 of 1,500 questions (index overlap 91.16 / 87.55 / 84.00\% at 192 / 128 / 64). DivPrune reads only the image, and the 1,500 questions use 482 distinct images: per image, identical on 482 / 482 run to run and on 2 / 10 / 28 of 482 across the two GPUs (overlap 91.30 / 87.85 / 84.48\%). DivPrune has no random draw and no fp16 finite difference: a greedy max--min over cosine distances computed by two GPUs' kernels is enough to diverge. Its aggregate accuracy transfers: DivPrune@64 scores 84.11 F1 on the RTX 3090 and 84.26 on both the Orin and the A100, with 95\% intervals of the difference containing zero.

For ToMe, the cross-GPU excess over run-to-run is only \textbf{$\sim$5--7 points}. Most of ToMe's instability is in the method's own kernel, not the hardware.

\subsection{Four measured comparisons (read with the split above)}
\begin{center}\footnotesize
\begin{tabularx}{\linewidth}{@{}>{\raggedright\arraybackslash}X>{\raggedright\arraybackslash}X>{\raggedright\arraybackslash}X>{\raggedright\arraybackslash}X@{}}
\toprule
\# & where & what differs & what does not \\
\midrule
1 & ToMe, eager vs SDPA attention (\textbf{not a backend effect}) & A max abs difference of 171 at layer $-$2 (ToMe@128) lies within the same-backend ranges on 9 images: SDPA vs SDPA \textbf{64--197}, eager vs eager \textbf{89--209}, eager vs SDPA 85--209. The difference is ToMe's run-to-run nondeterminism, not the backend. The genuine backend effect (unpatched) is 0.6--4.2 & token counts exactly \{192, 128, 64\} \\
2 & ZOO-Prune SADS, \textbf{two formulations of the same cosine} (the released broadcast vs a normalised matmul, tried and rejected; not the memory-optimised row, whose 16-row evaluation order is bit-identical, Sec. D) & entries differ by one fp16 ulp in $\sim$25\% of the matrix; identical selections 30/30 at 64, 24/30 at 128, 18/30 at 192 & the mathematics (not the arithmetic); budget \\
3 & NF4 quantisation, \textbf{two GPUs of the same compute capability} (GA106 vs GA102, both sm\_86) & double-quantisation offsets in 31 of 224 modules (the 7th significant digit) & all packed 4-bit codes \\
4 & ToMe, \textbf{RTX 3060 vs Jetson Orin} (sm\_86 vs sm\_87) at 64 tokens & post-merge features: cosine 0.07--0.27 between devices. Mostly run-to-run nondeterminism (table above), not hardware & generated tokens 9/9; token counts \\
\bottomrule
\end{tabularx}
\end{center}
\textbf{Instance 4 in detail.} Unpruned, the two devices' CLIP features differ by only 0.7--1.8\% relative L2. That divergence starts at the patch-embedding convolution, so it comes from hardware arithmetic, not from any method. ToMe@64 turns that small difference into \textbf{completely different} merged features. Yet the answers to all nine questions are identical.

\subsection{What we measure to bound it}
\begin{enumerate}[leftmargin=*,itemsep=1pt,topsep=2pt]
\item \textbf{Merge divergence per budget.} ToMe's own source tracking (upstream \texttt{merge\_source}, enabled only in this diagnostic; it does not change the computation) records which input patches form each merged token. We report the fraction of merged groups with no exact counterpart on the other device, for 3060 vs 3090 (same architecture) and 3060/3090 vs Orin (different architecture). Orin vs 3060 differs in 48.1 / 61.2 / 79.9\% of groups at 192 / 128 / 64, Orin vs 3090 in 46.4 / 59.8 / 78.3\%, against 41.3 / 54.5 / 73.9\% run to run on the 3060: $\sim$5--7 points of cross-device excess, the same as between the two sm\_86 GPUs.
\item \textbf{Accuracy transfer.} ToMe@64 on the same 1,500 POPE questions on the Orin and the 3090: per-question disagreement, an exact McNemar test, and a paired-bootstrap 95\% CI of the F1 difference. F1 is 84.07 on the Orin and 83.73 on the 3090; 90 of 1,500 answers differ; McNemar p = 0.75; $\Delta$F1 95\% CI [$-$1.11, 1.76].
\begin{itemize}[leftmargin=*,itemsep=1pt,topsep=2pt]
\item \emph{The null it is read against:} the same configuration run twice on one GPU (RTX 3060) (registered before the comparison, 10 runs, 45 pairs): F1 82.47--84.32 (range 1.85, SD 0.547); 62--96 answers differ pairwise (median 80, 95th percentile 92). ToMe is not deterministic run-to-run, so cross-device disagreement only means something above that baseline. The Orin's 90 differing answers fall inside that null (62--96, median 80; 10 runs, 45 pairs).
\item \emph{Why it matters:} the accuracy campaign runs on one device, on the premise that accuracy is device-independent at matched precision. \emph{Result:} this test supports the premise for ToMe@64, the configuration with the largest run-to-run and cross-device merge divergence among those that run on the Orin; ZOO-Prune cannot be tested on the Orin (it runs out of memory at every budget, released and memory-optimised).
\end{itemize}
\end{enumerate}
\subsection{Consequences for reporting}
\begin{itemize}[leftmargin=*,itemsep=1pt,topsep=2pt]
\item \emph{Backend:} \texttt{attn\_impl} is pinned and recorded for every accuracy run. ToMe rows measured under different backends are not like-for-like.
\item \emph{Efficiency claims are unaffected:} token counts are exact on every device and backend.
\item \emph{Bit-exact reproducibility of selections} across devices is not achievable for these methods in fp16, and should not be expected of them.
\end{itemize}

\subsection{NF4 quantisation differs between GPUs}
Quantising an identical fp16 checkpoint to NF4 (bitsandbytes 0.45.3, double quantisation) on two GPUs \textbf{of the same compute capability} yields files that differ. The same GPU reproduces its own file exactly.

\textbf{Same GPU.} Two quantise-on-load runs on the RTX 3060, in separate processes, are bit-identical to each other and to the canonical file in all \textbf{1,806 tensors}.

\textbf{Two GPUs, RTX 3060 (GA106, 28 SMs) vs RTX 3090 (GA102, 82 SMs), both sm\_86:}

\begin{itemize}[leftmargin=*,itemsep=1pt,topsep=2pt]
\item \emph{Identical:} the packed 4-bit codes, in all 224 quantised modules. The per-block absmax is an exact maximum.
\item \emph{Different:} the double-quantisation offset, \texttt{offset = absmax.mean()} (float32), in \textbf{31 of 224 modules}, in about the 7th significant digit. For example, \texttt{layers.1.mlp.up\_proj}: 0.04484105482697487 (3060) vs 0.04484105110168457 (3090). That changes \texttt{nested\_absmax} in those 31 modules, and the 8-bit absmax codes in 8 of them.
\item \emph{Which modules:} \textbf{all 31 are MLP projections} (\texttt{gate\_proj} 13, \texttt{up\_proj} 10, \texttt{down\_proj} 8 of 32 each), whose mean runs over \textbf{704,512} block scales. \textbf{None of the 128 attention projections} (262,144 scales) diverge. The longest reductions diverge, consistent with a summation order set by the launch configuration. Traced below.
\item \emph{Magnitude:} $\sim$1e-7 relative in the dequantised weights, far below NF4's own $\sim$1--2\% quantisation error. Numerically negligible; it rules out bit-exact reproduction.
\end{itemize}
\textbf{A third GPU, of a different architecture.} The RTX 4060 Ti (AD106, 34 SMs, \textbf{sm\_89}) quantises to a file that is \textbf{bit-identical to the RTX 3090's} in all 1,806 tensors. Both differ from the RTX 3060's (canonical) file in the \textbf{same 70 tensors}: 8 absmax, 31 nested absmax and 31 quant-state blobs, all in MLP projections.

\begin{itemize}[leftmargin=*,itemsep=1pt,topsep=2pt]
\item \emph{What this rules out:} the divergence is not a property of compute capability. Two architectures agree, and one GPU of the same architecture as one of them does not.
\item \emph{What it fits:} a summation order set by the launch configuration. Here the GA106's 28 SMs differ from the 34 and 82 SMs of the other two cards.
\end{itemize}
\textbf{Traced to the operation.} bitsandbytes computes the double-quantisation offset as \texttt{absmax.mean()} in float32 on the GPU. The per-block absmax is an exact maximum, so it is identical everywhere. We computed that absmax on the CPU from the pinned fp16 checkpoint and ran only \texttt{tensor.mean()} on each GPU:

\begin{center}\footnotesize
\begin{tabularx}{\linewidth}{@{}>{\raggedright\arraybackslash}X>{\raggedright\arraybackslash}X>{\raggedright\arraybackslash}X>{\raggedright\arraybackslash}X@{}}
\toprule
tensor & RTX 3060 (28 SMs) & RTX 3090 (82 SMs) & RTX 4060 Ti (34 SMs) \\
\midrule
\texttt{layers.1.mlp.up\_proj} absmax (704,512 values) & 0.04484105482697487 (\texttt{3d37ab41}) & 0.04484105110168457 (\texttt{3d37ab40}) & 0.04484105110168457 (\texttt{3d37ab40}) \\
\texttt{layers.1.\allowbreak{}self\_attn.\allowbreak{}q\_proj} absmax (262,144 values) & 0.06463521718978882 (\texttt{3d845f78}) & 0.06463521718978882 (\texttt{3d845f78}) & 0.06463521718978882 (\texttt{3d845f78}) \\
\bottomrule
\end{tabularx}
\end{center}
\begin{itemize}[leftmargin=*,itemsep=1pt,topsep=2pt]
\item \emph{The MLP tensor:} the two GPUs' means differ by \textbf{one float32 ulp}. Each equals, bit for bit, the offset stored in that GPU's quantised file.
\item \emph{The attention tensor:} identical.
\item \emph{Conclusion:} the divergence is PyTorch's float32 mean reduction, whose summation order depends on the device. It is \textbf{outside bitsandbytes}, and it appears only on the longest reductions. The 4060 Ti, predicted \texttt{3d37ab40} in advance, gave \texttt{3d37ab40}.
\end{itemize}
\textbf{Consequence for this study.} NF4 is distributed as \textbf{one checkpoint}, and every device verifies its sha256 before loading (Sec. A.1). On the 4060 Ti, whose inbound link was too slow to ship 4.5 GB, the canonical file was \textbf{reconstructed} from a local quantisation plus the 70 canonical tensors (6 MB), and accepted only on a whole-file sha256 match. Quantising on load per device would have measured a slightly different model on each device. The file is also reproducible by recipe on the GPU that made it: ``quantise LLaVA-1.5-7B @ b234b804 with bitsandbytes 0.45.3 on a GA106 sm\_86 GPU''.

\FloatBarrier
\section{The cost model in full}\label{sec:supp-costmodel}
\subsection{The model}
Latency is a sum of four stages: vision, selection, prefill and decode. Each stage is predicted from the configuration's shapes and the device's measured descriptors:

\begin{itemize}[leftmargin=*,itemsep=1pt,topsep=2pt]
\item a roofline term: FLOPs and bytes over measured kernel throughput and measured memory bandwidth;
\item a host-dispatch term: kernel launches and host syncs, counted from a profiled forward, times the device's measured per-op host cost and sync latency.
\end{itemize}
The two terms overlap (\texttt{max(roofline, host) + syncs}). Each device has \textbf{one} fitted number, an efficiency factor $\eta$, fitted on its Track A rows.

\textbf{History before the freeze.} The form was revised twice after inspecting Track A errors, before anything was frozen:

\begin{enumerate}[leftmargin=*,itemsep=1pt,topsep=2pt]
\item The first version mapped vision and prefill to memory bandwidth. It failed the 4060 Ti's registered predictions (that card is faster than the 3060 on both stages despite lower bandwidth), so a compute term was added.
\item The sum form of host dispatch was replaced by the overlap form, because CUDA launches are asynchronous. NF4 prefill was mapped to a measured dequantisation cost plus an fp16 GEMM.
\end{enumerate}
Both versions were reported side by side. The model was then frozen, at a recorded commit, before the tests below. The only change since is v3.1, which fills kernel descriptors that the 3090's benchmark had omitted. That is a specification fix, not a refit.

\subsection{The discipline}
Every test below was registered before its measurement existed: the per-row predictions, and the rule that would reject them. A stage passes if its median absolute relative error is within 2$\times$ the device's in-sample median. The rank test passes if Kendall $\tau$ exceeds 2$\cdot$$\tau_{\mathrm{in}}$ $-$ 1. Nothing was refit after scoring. $\tau_{\mathrm{in}}$ is the registered fit's in-sample $\tau$ over all of that device's rows (RTX 3090 0.651 at registration, 0.694 after v3.1; RTX 3060 0.839; Orin 0.867). It is not the $\tau$-b of the retrospective table in I.5.

\subsection{Prospective results}
\begin{center}\footnotesize
\begin{tabularx}{\linewidth}{@{}>{\raggedright\arraybackslash}X>{\raggedright\arraybackslash}X>{\raggedright\arraybackslash}X>{\raggedright\arraybackslash}X@{}}
\toprule
test & what changes & stages within the registered line & rank \\
\midrule
\textbf{Track B} (LLaVA-1.5-7B fp16, 3090; the model was fitted on NF4) & precision & vision, select, prefill; \textbf{decode rejected by 0.3 points} & \textbf{passes}: $\tau$ 0.805 vs threshold 0.302 \\
\textbf{Track D} (Qwen2.5-VL-3B; 7 cells over 4 GPUs) & model \textbf{and} implementation & decode \textbf{7 / 7}; vision 3 / 7; prefill 1 / 7; select 3 / 7 & \textbf{rejected in 6 of 7 cells} (passes only on the 3090 @1024) \\
\textbf{A100} (rented container, never seen; $\eta$ from the leave-one-device-out rule) & device & NF4 end-to-end 13.6 \%, fp16 18.7 \% in the grid container (within tolerance); its one per-device estimate (unpruned 2,183.6 ms) misses the other seven containers' unpruned runs by 46--197 \%; fp16 prefill rejected & \textbf{rejected at both precisions}; the grid container was the slowest of the eight measured; 94 \% of that container's 378 method pairs differ by less than 3.6 \% \\
\textbf{SparseVLM} (LLaVA NF4, Track A; the 3090, the 3060 and the Orin, its rows under the final protocol) & method (leave-method-out: the model was never fitted on it) & vision 3 / 3; decode 3 / 3; prefill 1 / 3 (rejected on the 3090 against v3.1's 8\% line and on the 3060, 3.3 \% against 3.0 \%); the Orin is scored on one clean row (128) & \textbf{passes on 3 / 3} as registered, mixing its rows into each device's fitted rows ($\tau$ 0.76 / 0.87 / 0.88 vs 0.39 / 0.68 / 0.73); on SparseVLM's own pairs, computed after the fact, $\tau$ 1.00 / 0.97 / 1.00 (87 / 78 / 31 pairs) \\
\bottomrule
\end{tabularx}
\end{center}
\emph{Track B, secondary and post hoc.} The 3090's $\eta$ carried a descriptor bug at registration. Rescored with v3.1, decode passes and prefill fails against v3.1's tighter line. The registered verdict above stands.

The cost model's rank tests pass across precision (on the 3090) and across method (SparseVLM, on which it was never fitted, including that method's 64 host syncs per decode token), within one model implementation. It fails across model implementations, and its rank test fails on a rented A100 whose containers differ 2.7$\times$. The SparseVLM predictions were registered on 31 Oct from the earlier port's launch counts and are scored against rows re-timed under the final protocol; the RTX 4060 Ti, which was no longer available, is not scored.

\subsection{Why the failures are informative}
Track D's misses fall in prefill (6 of 7 cells), in vision (4 of 7), in selection (4 of 7; a stage of a few ms, so relative errors exceed 100 \%) and in the rankings that depend on them. In transformers 4.49, the Qwen2.5-VL vision encoder passes 3-D tensors to \texttt{scaled\_dot\_product\_attention}. torch 2.5.1 then refuses its fused kernels and runs the fp32 math path over the full masked sequence. No FLOP or launch count sees this.

A counterfactual that adds the batch axis, and changes nothing else, removes it. The effect depends on the device:

\begin{itemize}[leftmargin=*,itemsep=1pt,topsep=2pt]
\item \textbf{4060 Ti:} the default encoder is 2.0$\times$ slower at 256 tokens and 3.7$\times$ slower at 1024. VisionZip's whole Qwen speed lead was the artefact, and it becomes the slowest row. With every method on its fast path (measured on the RTX 3090, Sec. E) the pruned methods lie within 4.2 \% of one another.
\item \textbf{Orin:} the same artefact costs 1.24$\times$ at 256. ToMe's lead survives.
\end{itemize}
The vision stage's prospective rejection prompted the diagnosis. Upstream transformers changed this attention in 4.53 / 4.54, so the ranking a reader observes depends on their library version.

\subsection{Within LLaVA, as measured (retrospective, labelled)}
On Track A, the data the model was built on, retrospective cross-validation uses:

\begin{itemize}[leftmargin=*,itemsep=1pt,topsep=2pt]
\item the frozen $\eta$, with no refit;
\item the frozen fit's launch counts;
\item $\tau$-b, with measured ties under the tie rule.
\end{itemize}
SparseVLM is excluded because its latency is a prospective test (above). These are \emph{not} prospective tests.

\begin{center}\footnotesize
\begin{tabularx}{\linewidth}{@{}>{\raggedright\arraybackslash}X>{\raggedright\arraybackslash}X>{\raggedright\arraybackslash}X@{}}
\toprule
device & e2e error in-sample / leave-one-device-out / leave-one-method-out & $\tau$-b (same order) \\
\midrule
RTX 3090 & 14.9 / 15.0 / 14.9 \% & 0.71 / 0.72 / 0.70 \\
RTX 4060 Ti & 15.4 / 19.6 / 15.4 \% & 0.87 / 0.90 / 0.84 \\
RTX 3060 & 9.9 / 8.7 / 9.9 \% & 0.84 / 0.84 / 0.84 \\
Orin Nano & 15.4 / 14.4 / 15.4 \% & 0.87 / 0.87 / 0.85 \\
\bottomrule
\end{tabularx}
\end{center}
Holding out a device or a method barely changes either number.

\emph{Why the 3090's prospective $\tau$ (0.80) exceeds its in-sample $\tau$ (0.71).} This is an observation, not a test. On the same 25 configurations, the fp16 latencies are more spread out than the NF4 ones:

\begin{itemize}[leftmargin=*,itemsep=1pt,topsep=2pt]
\item \textbf{Track A (NF4):} e2e range 10.6\%; 61\% of pairs lie within 3.6\% of each other.
\item \textbf{Track B (fp16):} e2e range 16.7\%; 54\% of pairs lie within 3.6\%.
\end{itemize}
With fewer pairs inside the model's error, fewer pairs flip. Both values are $\tau$-b. The 3090's measured ties (random, ToMe and DivPrune at 64 tokens) enter Track A's. Track B has no fp16 repeats, so no measured tie enters it; carrying the NF4 tie group over changes nothing (0.801). Ties enter pairwise, as measured: on the 4060 Ti the tie relation is not transitive (FastV ties ToMe but not random).

\textbf{A rank that depends on the thermal start state (3090).} Under the tie rule, FastV@64 and DivPrune@64 differ by 31.5 ms against a 28.2 ms threshold. The two rows started in different thermal states: DivPrune's repeats at 22--28 $^\circ$C (fans still running), FastV's mostly at 40--41 $^\circ$C (the 3090's fan-stop idle). FastV's one cool-start repeat (1,267.6 ms) is its fastest, and it alone would lie inside the tie threshold (24.1 ms from DivPrune's median). So this ranking difference holds under the registered rule but depends on the start state. A measured ``A faster than B'' can be a property of the thermal state as much as of the methods, even with clocks pinned. The tie-rule verdict is entered as measured (different). The other 3090 differences (SparseVLM, ZOO-Prune-memopt, $\ge$ 65 ms) do not depend on it.

\subsection{What the selector claims, and what it does not}
\begin{itemize}[leftmargin=*,itemsep=1pt,topsep=2pt]
\item \textbf{Measure-then-select.} On a new device or model, a short per-stage measurement of each candidate feeds the accuracy--latency front. The cost model is a screening prior and a diagnostic, not the selector's authority.
\item \textbf{Feasibility first.} Whether a configuration fits (OOM, swap) comes from measurement (Track A on the Orin; Track D feasibility at 1024).
\item \textbf{Not claimed:} zero-shot selection of (method, budget) for an unseen model implementation.
\end{itemize}
\textbf{The cost of trusting another device's ranking (retrospective; rule registered before computing; the 3090's and 4060 Ti's measured ties entered, pairwise).}

The rule:

\begin{itemize}[leftmargin=*,itemsep=1pt,topsep=2pt]
\item \emph{Candidates:} the published implementations at 192 / 128 / 64, plus unpruned. OC-VTP@64 is held out.
\item \emph{Accuracy:} POPE F1 at NF4. The floor is the unpruned F1 minus 2 ($\ge$ 83.60).
\item \emph{Feasible:} the configuration's Track A record is \texttt{ok} on that device.
\item \emph{Choices:} the target's own best (lowest latency) is compared with the 3090's choice run on the target.
\end{itemize}
\begin{center}\footnotesize
\begin{tabularx}{\linewidth}{@{}>{\raggedright\arraybackslash}X>{\raggedright\arraybackslash}X>{\raggedright\arraybackslash}X>{\raggedright\arraybackslash}X>{\raggedright\arraybackslash}X>{\raggedright\arraybackslash}X@{}}
\toprule
target & own best & 3090's choice on the target & latency regret & F1 difference & not feasible on the target (above the floor) \\
\midrule
RTX 4060 Ti & DivPrune@64 / ToMe@64 (a tie) & DivPrune@64 / ToMe@64 & 0 / 0 (ties) & 0 / $-$1.65 & none \\
RTX 3060 & ToMe@64 & DivPrune@64 / ToMe@64 (a tie on the 3090) & +1.0 \% (within the 3.6 \% caveat) / 0 & +1.65 / 0 & ZOO-Prune $\times$ 3 (OOM) \\
Orin Nano & DivPrune@64 & DivPrune@64 / ToMe@64 (swapped in its first attempt; 8 of 10 runs clean) & 0 / --- & 0 / --- & never clean: unpruned, ZOO-Prune $\times$ 3 (OOM); swap on some attempts: ToMe@64, OC-VTP@192 \\
\bottomrule
\end{tabularx}
\end{center}
Under this floor, the top of the front barely moves between devices: wherever the 3090's pick runs, it costs at most $\sim$1\% elsewhere. Two things carry the device dependence instead:

\begin{itemize}[leftmargin=*,itemsep=1pt,topsep=2pt]
\item \textbf{Feasibility.} Four of the 3090's twelve above-floor candidates never run cleanly on the Orin, and two more swap on some attempts.
\item \textbf{The middle of the ranking,} where the inversions sit (Track A's Kendall-$\tau$ matrix). Whether another floor would change the pick is not computed: one floor was registered.
\end{itemize}
On the 3090, DivPrune@64 and ToMe@64 tie under its five repeats, so the 3090's choice is the pair. On the Orin, ToMe@64 swaps on some attempts (8 of 10 runs clean): one of the two choices the 3090 would hand over does not run cleanly every time there.

\textbf{All twelve directions, and the reader's choice} (retrospective; rule registered before computing).

\begin{itemize}[leftmargin=*,itemsep=1pt,topsep=2pt]
\item \emph{Device to device:} across the 12 ordered pairs of our four GPUs, every transfer that runs on its target costs $\le$ 1.0\% latency. Three transfers to the Orin hand over ToMe@64, which swaps there: the 3060's choice, and one of the tied pair DivPrune@64 / ToMe@64 chosen on the 3090 and on the 4060 Ti.
\item \emph{Choosing from the published tables:} a reader who takes the highest published POPE at a budget, among methods that run on the device, picks ZOO-Prune on the 3090 and 4060 Ti. That costs 6--17\% latency over the device's own best, for at most 0.8 F1. On the 3060 and the Orin, ZOO-Prune does not fit (OOM). The reader falls back to DivPrune, which costs 0--12\%.
\end{itemize}
The per-device figure below plots predicted vs measured end-to-end latency (stage sum: vision + select + prefill + 32 $\times$ decode), one panel per device; main-text Fig. 2 pools these panels. The dashed line is y = x. Grey: in-sample (Track A, retrospective). Prospective tests, each registered before its measurement: Track B (fp16 LLaVA, 3090), Track D (Qwen2.5-VL; filled = 256, hollow = 1024) and SparseVLM (a method the model was never fitted on; the 3090, the 3060 and the Orin). Rejected cells (registered rule):

\begin{itemize}[leftmargin=*,itemsep=1pt,topsep=2pt]
\item Track B (3090): decode
\item Track D RTX 3090 @256: select, prefill, rank
\item Track D RTX 3090 @1024: vision, select, prefill
\item Track D RTX 4060 Ti @256: prefill, rank
\item Track D RTX 4060 Ti @1024: vision, rank
\item Track D RTX 3060 @256: vision, select, prefill, rank
\item Track D RTX 3060 @1024: vision, select, prefill, rank
\item Track D Jetson Orin Nano @256: prefill, rank
\item SparseVLM RTX 3090: prefill stage
\item SparseVLM RTX 3060: prefill stage
\end{itemize}

\begin{figure}[h]\centering\includegraphics[width=\linewidth,height=0.62\textheight,keepaspectratio]{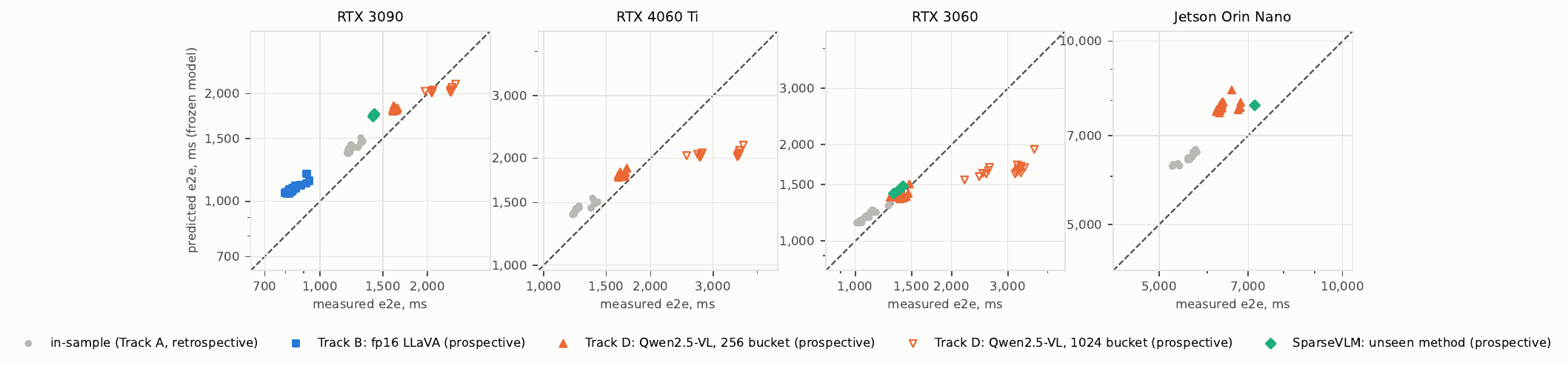}\caption{\textbf{Predicted vs measured end-to-end latency per device.} The frozen cost model's prediction against the measured stage sum (vision + select + prefill + 32 $\times$ decode), one panel per device, log--log; the dashed line is y = x. Grey: in-sample LLaVA NF4 rows (retrospective). Prospective tests, each registered before its measurement: fp16 LLaVA (RTX 3090), Qwen2.5-VL (filled = 256 bucket, hollow = 1024) and SparseVLM (a method the model never saw). The main text's figure pools these panels.}\label{fig:supp-costmodel_pred_vs_obs}\end{figure}

\FloatBarrier
\section{Limitations in full}\label{sec:supp-limitations}
\textbf{One datacenter GPU, rented.} The source papers report efficiency on A100 / A800, A6000 / L40S and similar GPUs. Our datacenter point is a rented A100 80GB (Modal), served as SXM4 or PCIe.

\begin{itemize}[leftmargin=*,itemsep=1pt,topsep=2pt]
\item \emph{What it is:} clocks cannot be pinned in the container (every record says so); the host CPU is the provider's and its model is not exposed; co-tenancy on the host is outside our control. The environment is the same lockfile, the code the committed tree, the NF4 checkpoint byte-identical (shard hashes checked).
\item \emph{What it shows:} its decode is host-bound (35.0--36.8 $\mu$s per op at NF4 in the descriptor container, against the RTX 3090 guest's 20.5--22.9). Eight containers measured the same unpruned run at 736--1,972 ms (decode 20.2--57.7 ms per token); two of the five repeat containers were the PCIe variant. These numbers describe the containers we were given, not the A100 as a chip.
\item \emph{Repeats:} one container timed every method under the final protocol (main-text Tab. 2); the original grid container, the one the cost model was tested in, timed every method except that its SparseVLM rows come from the earlier port and are superseded; five repeats of the @64 rows ran one per container. Because containers differ by up to 2.7$\times$, methods are compared only within a container, and there, two variants with identical selections differ by up to 6.5 \%, so a single container does not order the methods.
\item \emph{Bandwidth for reference:} 1,696.7 GB/s measured in the container (datasheet 2,039); the 3090's 827 (936).
\end{itemize}
\textbf{The device ladder.} Six devices over four hardware classes, with measured copy bandwidths: QCS6490 11.4 GB/s (a CPU-side DRAM copy, a proxy measured differently from the GPUs' device-side figures) $\to$ Orin 78 $\to$ 4060 Ti 245 $\to$ 3060 333 $\to$ 3090 827 $\to$ A100 (cloud) 1,697 GB/s. The 4060 Ti (newer, more VRAM, less bandwidth than the 3060) was admitted under a disclosed protocol: measured from its own CPU cores 16--31, in an exclusive window.

\textbf{One primary model.} Track A uses LLaVA-1.5-7B, the model on which the source papers' budgets \{192, 128, 64\} are defined. Qwen2.5-VL-3B is the generalisation check (Track D: the 3060, 3090 and 4060 Ti at both token buckets, the Orin at 256). Conclusions about a 7B model at NF4 on an 8 GB edge board may not transfer to smaller models, which fit with headroom. No high-resolution model (LLaVA-NeXT) is run, so VisionZip's and ZOO-Prune's own speed claims, both measured on LLaVA-NeXT with its 2,880 visual tokens, are not re-measured: for those methods we audit the LLaVA-1.5 accuracy rows and measure the released LLaVA-1.5 configuration. VisionZip's selections were checked for repeatability on one GPU only, never across GPUs.

\textbf{QCS6490: vision encoder only.} On Hexagon v68 we run the CLIP vision encoder (Track E). Full VLM decode is out of scope: Qualcomm's LLM tooling requires v73+, and plain w8a16 cannot load attention on v68 (a MatMul of two 16-bit activations is refused). Its energy is the battery-manager reading (V$\cdot$I at the PMIC battery terminal of a board with no battery fitted). It tracks load, but it is \textbf{not whole-board power} and is not comparable to the Orin's module rail or to NVML board power, so QCS6490 energy is compared only within the QCS6490. NPU inputs are the GPU pipeline's own preprocessed tensors, so NPU latency is encoder-only and compared only with the GPUs' vision-encoder stage, which also excludes preprocessing.

\textbf{Ambient temperature.} Ambient temperature was not controlled or recorded; devices ran in ordinary indoor conditions, so absolute temperatures are not comparable across devices, and we report changes from each device's idle state.

\textbf{One power mode per device.} The Orin is measured at a fixed, named 25 W mode, not the uncapped MAXN SUPER, which would describe our cooling rather than the device. Peak performance on that board is therefore higher than we report.

\textbf{Accuracy benchmarks.} LLaVA-1.5-7B is evaluated on POPE (full), MME and MMBench en-dev (full), TextVQA (full validation) and GQA (a committed 2,000-question seeded subset). Qwen2.5-VL is evaluated on POPE only, as planned. MME and TextVQA use LLaVA's \texttt{vicuna\_v1} template and the other three llava-hf's, after the disclosed validation in Sec. B. LLaVA-1.5-7B accuracy is measured on one device (the 3090; Qwen2.5-VL on one device per bucket), on the premise that it transfers at matched precision. That premise is tested on two configurations, not on every row: ToMe@64 (1,500 questions, Orin vs 3090), whose cross-device difference lies inside the same-device run-to-run null measured on the 3060 (10 runs, 45 pairs), and DivPrune@64 (3090 vs Orin and A100; 84.11 vs 84.26 and 84.26 F1, 95\% intervals of the difference containing zero). Unpruned NF4 also matches across the 3060 and the 3090 under identical protocols (GQA 60.90 vs 60.85; MMBench circular 62.76 on both).

\textbf{The reproduction split is small, and was named after the fact.} We named the native and adaptation groups after seeing the ToMe and FastV results, and the six adaptation rows come from one source table (SparseVLM's first preprint, reprinted unchanged by VisionZip and ZOO-Prune). Native 14/15 vs adaptation 0/6 comes from seven methods; Fisher's exact test at the method level (4 of 5 against 0 of 2) gives p = 0.14, so the split carries no significance claim. The mechanism, not the statistic, carries the claim; its predictions for further methods were registered afterwards (Sec. C).

\textbf{Thresholds and readings revised after seeing data.} Two pre-registered thresholds were revised, and two readings were made after seeing data (all four are detailed in Sec. A.11):

\begin{itemize}[leftmargin=*,itemsep=1pt,topsep=2pt]
\item the cross-device feature tolerance (calibrated on two sm\_86 GPUs; it did not transfer to sm\_87);
\item the swap-invalidation rule (it could not separate our process being swapped from ambient zram activity);
\item SparseVLM's reference version: first compared with its preprint, then with the ICML version we cite (see Reference and model revisions below);
\item SparseVLM port fidelity: a rule to repair a port ``diverging'' from the release had no tolerance, and the observed difference (1--2 boundary tokens of 303, identical counts and answers) was read after the fact as numerical, not a logic deviation.
\end{itemize}
Both revisions are disclosed with the original criteria. Every remaining threshold was calibrated before use or replaced by recording the quantity and deciding at analysis.

\textbf{Simulation is not unified memory.} A VRAM cap on a discrete GPU predicted that unpruned LLaVA-1.5-7B NF4 fits the Orin. It does not: the cap cannot count $\sim$1.6 GB of host-side overhead that shares the Orin's single pool. Simulated results are labelled and never merged with device results.

\textbf{Workload.} Latency is measured at batch size 1, with greedy decoding of a fixed 32 tokens (EOS ignored) over a seeded POPE sample. Longer generations, larger batches or other prompt mixes shift the prefill/decode balance, and with it the benefit of token reduction.

\textbf{SparseVLM's time on the RTX 4060 Ti is not reported.} SparseVLM's latency is reported under the final timing protocol only (Sec. A); the RTX 4060 Ti was no longer available when those rows were measured, so its SparseVLM cell is empty.

\textbf{Reference and model revisions.} We first compared SparseVLM against its preprint and changed the reference to the ICML version we cite, after our first analysis; against the preprint, 12 of 15 native rows reproduce (13 in our pipeline). OC-VTP is scored against its v2 table, which the audit archived before our rows existed; against its v1 table it would also miss at 128 tokens, so with both earlier versions 11 of 15 native rows reproduce. The cost model's form was revised twice on its in-sample errors before it was frozen; both revisions are reported in Sec. I.

\textbf{Contact with authors.} The SparseVLM authors were contacted on 29 Sep 2026 and the OC-VTP authors on 2 Nov 2026; there was no reply at the time of submission.

\end{document}